\ifx\XeTeXversion\undefined\pdfoutput=1\fi
\PassOptionsToPackage{table}{xcolor}
\documentclass{article}

\usepackage{iclr2027_conference,times}
\usepackage{amsmath,amssymb,bm}
\usepackage{booktabs}
\usepackage{graphicx}
\usepackage{float}
\usepackage{placeins}
\usepackage{multirow}
\usepackage{array}
\usepackage{tabularx}
\usepackage{subcaption}
\usepackage[most]{tcolorbox}
\usepackage{microtype}
\usepackage{url}
\definecolor{LinkNavy}{HTML}{1B3B6F}
\definecolor{LinkPurple}{HTML}{7A0066}
\usepackage[
  colorlinks=true,
  linkcolor=LinkNavy,
  citecolor=LinkNavy,
  urlcolor=LinkPurple
]{hyperref}
\usepackage{amsmath,amsfonts,bm}

\def\eqref#1{equation~\ref{#1}}

\def\1{\bm{1}}

\DeclareMathAlphabet{\mathsfit}{\encodingdefault}{\sfdefault}{m}{sl}
\SetMathAlphabet{\mathsfit}{bold}{\encodingdefault}{\sfdefault}{bx}{n}

\newcommand{\SparseOPD}{\textsc{SparseOPD}}
\newcommand{\CEOnly}{\textsc{CE}}
\newcommand{\FKL}{\textsc{FKL}}
\newcommand{\OPDCE}{\textsc{OPD-CE}}
\newcommand{\OPDFKL}{\textsc{OPD-FKL}}
\newcommand{\OPDRKL}{\textsc{OPD-RKL}}

\newcommand{\GRPO}{\textsc{GRPO}}
\newcommand{\OPRD}{\textsc{OPRD}}

\definecolor{DenseGray}{HTML}{4D4D4D}
\definecolor{CEBlue}{HTML}{0072B2}
\definecolor{FKLGreen}{HTML}{009E73}
\definecolor{OPDFKLRed}{HTML}{D55E00}
\definecolor{QwenBlue}{HTML}{3157E5}
\definecolor{MinistralOrange}{HTML}{F4511E}
\definecolor{ReferenceRow}{HTML}{F2F2F2}
\definecolor{OPDRow}{HTML}{DDF3F5}

\newtcolorbox{AcademicBox}[1][]{
  enhanced,
  colback=white,
  colframe=DenseGray!55,
  colbacktitle=ReferenceRow,
  coltitle=black,
  title={#1},
  fonttitle=\bfseries,
  boxrule=0.6pt,
  arc=1pt,
  left=6pt,
  right=6pt,
  top=5pt,
  bottom=5pt
}

\title{Learn from Your Better Self: \\
On-Policy Recovery for Sparse Language Models}

\author{%
\textbf{Zhiyi Hong\textsuperscript{1,5,\textdagger},\quad Yi Yang\textsuperscript{1,5,\textdagger},\quad Quantong Qiu\textsuperscript{1,5,\textdagger},\quad Yihang Lou\textsuperscript{2},}\\[2pt]
\textbf{Jianye Hou\textsuperscript{3,5},\quad Wenwen Xia\textsuperscript{1,\textasteriskcentered},\quad Junwei Yang\textsuperscript{4},\quad Juntao Li\textsuperscript{1,5,\textasteriskcentered}}\\[5pt]
\normalfont\textsuperscript{1}Soochow University\quad\textsuperscript{2}Peking University\quad\textsuperscript{3}The Chinese University of Hong Kong\\[1pt]
\normalfont\textsuperscript{4}University of Cambridge\qquad\textsuperscript{5}Meta-Stone (Pinghu) Co., Ltd.\\[6pt]
\normalfont\raisebox{-0.18em}{\includegraphics[height=0.95em]{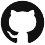}}\;\;Code:\;\url{https://github.com/ACEEE-1222/sparseOPD}\\[2pt]
\normalfont\raisebox{-0.18em}{\includegraphics[height=0.95em]{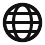}}\;\;Project:\;\url{https://aceee-1222.github.io/sparseOPD/}%
}

\iclrfinalcopy
\begin{document}
\raggedbottom

\maketitle
\lhead{Published as a conference paper at ICLR 2027}

\begingroup
\renewcommand\thefootnote{\textasteriskcentered}\footnotetext{Corresponding authors: \texttt{\{wwxia, ljt\}@suda.edu.cn}}%
\renewcommand\thefootnote{\textdagger}\footnotetext{Work completed during internships at Meta-Stone (Pinghu) Co., Ltd.}%
\endgroup
\setcounter{footnote}{0}

\begin{abstract}
Sparse attention reduces inference cost but can induce \emph{sparse reasoning
drift}, where early token deviations compound through autoregressive feedback,
degrading reasoning and prolonging generation. We introduce sparse on-policy
distillation (\textbf{SparseOPD}), which uses the original checkpoint's dense
execution as a privileged teacher to supervise next-token distributions on
trajectories generated by the evolving sparse student. Across Qwen3-4B,
Qwen3-14B, and Ministral-3-14B, SparseOPD improves mathematical reasoning and
code generation over cross-entropy recovery and fixed-trajectory distillation.
On AIME 2026, it nearly restores dense accuracy on Qwen3-4B and exceeds it on
Qwen3-14B. It also curbs excessive generation and retains a $1.73\times$
request-level speedup over dense inference on Qwen3-4B HMMT. Our analyses
localize on-policy gains to later sparse states and reveal that recovery
signals concentrate at low-probability token positions. This motivates
\textbf{LowP-40}, which supervises only the lowest-probability $40\%$ of tokens.
On Qwen3-4B, LowP-40 maintains recovery quality comparable to full-token
supervision while accelerating 
end-to-end training by $1.19\times$.
\end{abstract}
\section{Introduction}

Sparse attention is increasingly used in foundation models to reduce
long-context training and inference costs
\citep{deepseek2025v32,qwen2026qwen38next}. Native sparse
pretraining has preserved model quality at scale, but each candidate sparse
design must be trained and validated at pretraining scale, making alternatives
expensive to explore. Dense-to-sparse conversion offers a more flexible route:
it reuses a pretrained dense checkpoint and introduces sparse attention
afterward. Existing recovery uses continued language modeling with
cross-entropy (CE), alignment of attention selection or intermediate
representations, or both
\citep{lu2025moba,gao2024seerattention,xiao2024duoattention,shen2025ssa}.
Across these objectives, recovery operates on fixed training sequences. We
therefore ask: \emph{what should recovery supervise,
and on which states?}

\begin{figure*}[t]
  \centering
  \includegraphics[width=\textwidth]{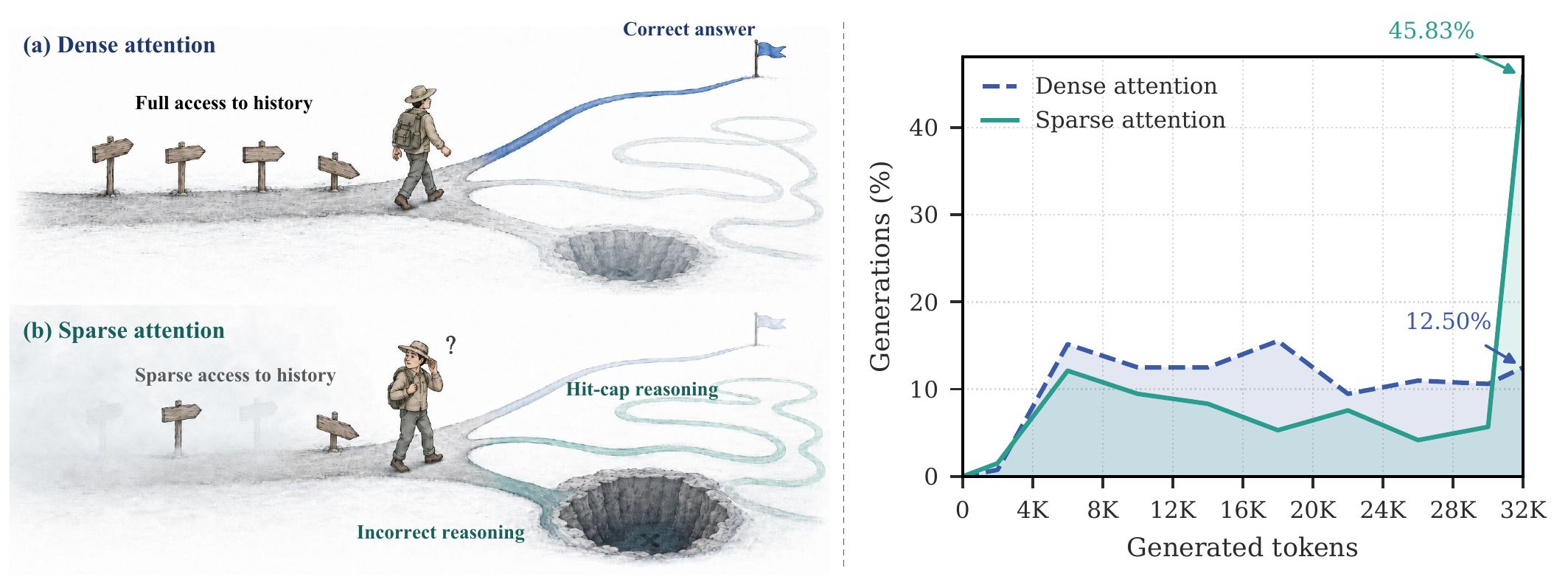}
  \caption{Sparse attention changes both the reasoning trajectory and
  generation cost.  \textbf{Left:} dense execution retains access to the full
  history, whereas sparse execution can omit relevant context and enter a
  different reasoning branch.  \textbf{Right:} on HMMT, sparse execution
  produces a heavier generation-length tail and more outputs at the 32K cap.
  The additional generated tokens offset part of its per-token speedup.}
  \label{fig:intro-sparse-trajectory}
\end{figure*}

Sparse execution changes the states visited during autoregressive generation:
once sparse decode changes a token, that token enters the prefix and conditions
every subsequent prediction. Our phase-controlled analysis
(Section~\ref{sec:prelim-reasoning-drift}) shows that sparse prefill primarily
affects long-context retrieval, whereas sparse decode drives reasoning
degradation and failed termination. Among failed sparse generations,
disagreement with the dense model grows after divergence even as entropy falls.
Figure~\ref{fig:intro-sparse-trajectory} illustrates this compounding drift and
the resulting generation-length tail, which offsets part of the per-token
acceleration from sparse attention.

These observations identify two requirements for effective sparse recovery.
First, recovery should preserve the dense next-token distribution. CE exposes
one token sampled from a dense trajectory and discards the probabilities
assigned to alternative continuations \citep{hinton2015distilling}.
Attention or representation alignment transfers internal structure; matching
the dense next-token distribution directly constrains predictive behavior.
Our gradient and held-out analyses identify sampled-target updates that move
the sparse model away from the dense distribution. Second, supervision must
cover the states visited by the sparse student. Fixed-sequence supervision
does not track the evolving sparse policy after divergence, and cross-state
replay shows that the benefit of sparse-state supervision grows along these trajectories, consistent
with student-generated distillation \citep{agarwal2023gkd}. Fixed-sequence
distillation supplies richer targets but preserves this state-coverage gap.
\emph{Recovery therefore requires dense distribution supervision on states
visited by the sparse student.}

These requirements lead directly to sparse on-policy distillation
(\textbf{SparseOPD}). Dense-to-sparse conversion provides a naturally aligned
teacher--student pair: the original dense checkpoint is frozen as the teacher,
and a sparse copy initialized from it becomes the student. They share the
tokenizer and initial weights. In each recovery training round, the current sparse
student generates trajectories, the dense teacher evaluates its next-token
distribution on the resulting sparse prefixes, and the student matches this
distribution using forward or reverse KL. The updated student then generates
the trajectories for the next round. Dense distribution matching supplies the
supervision signal, and trajectory refresh tracks the evolving sparse states.
Dense attention serves as privileged information during recovery.

Across Qwen3-4B, Qwen3-14B, and Ministral-3-14B, SparseOPD outperforms
both cross-entropy and distillation on fixed dense states in mathematical
reasoning and code generation while retaining the measured speedups of sparse
execution. It recovers Qwen3-4B AIME Mean@8 from $44.17\%$ to $63.33\%$
and Ministral-3-14B HMMT from $37.12\%$ to $50.38\%$, bringing both close to
their dense-attention performance. To make SparseOPD training more efficient, we introduce LowP-40, which supervises only the lowest-probability 40\% of tokens while maintaining comparable performance, accelerating end-to-end recovery by \(1.19\times\).

Together, we (i) uncover the mechanism of reasoning drift under sparse decode,
tracing how autoregressive state feedback turns early token divergence into
growing distribution mismatch, overconfidence, and failed termination;
(ii) demonstrate through gradient conflict, held-out loss, component ablations,
and cross-state replay that dense-distribution supervision and on-policy
sparse-state collection provide complementary recovery gains; and
(iii) develop SparseOPD, which combines both signals to improve
reasoning recovery while retaining the speedups of sparse execution.
More broadly, when an efficiency-oriented model transformation changes
autoregressive state visitation, the original model can supervise its
transformed counterpart on the states that transformation induces.

\section{Preliminary}
\label{sec:preliminary}

\subsection{Sparse Attention}
\label{sec:prelim-sparse-attention}

A decoder-only model receives a prompt $\bm{x}$ and autoregressively generates
$\bm{y}$.  At step $t$, its state is $s_t=(\bm{x},\bm{y}_{<t})$.  Dense causal
attention exposes each query to every preceding key and value, whereas sparse
attention selects only a subset.  For the same weights $W$, the two executions
can therefore induce different next-token distributions,
\begin{equation}
  p_{\mathrm{dense}}^{W}(\cdot\mid s_t),
  \qquad
  p_{\mathrm{sparse}}^{W}(\cdot\mid s_t).
  \label{eq:dense-sparse-distributions}
\end{equation}
Query-dependent sparse attention can select tokens, pages, or blocks from the
past context. A common distinction lies in how many are retained. Top-$k$
selection keeps the $k$ highest-scoring units
\citep{tang2024quest,lu2025moba,deepseek2025v32}, whereas top-$p$ selection
keeps the smallest set whose cumulative score mass reaches a target threshold
\citep{lin2025twilight,xu2025xattention}. 

Top-$k$ selection is the prevailing choice in recent sparse-attention works
\citep{tang2024quest,lu2025moba,yuan2025nsa,deepseek2025v32,qwen2026qwen38next}.
Accordingly, our main experiments use block-level top-$k$ selection during
both prefill and decode. Each query attends to mandatory sink and local blocks
together with a fixed number of globally selected blocks. We additionally evaluate top-$p$ selection in complementary experiments.

\subsection{Reasoning Drift in Sparse Decode}
\label{sec:prelim-reasoning-drift}

\begin{table}[!t]
  \centering
  \caption{Prefill--decode attribution with identical Qwen3-4B weights.}
  \label{tab:phase-attribution-2x2}
  \scriptsize
  \setlength{\tabcolsep}{1.5pt}
  \renewcommand{\arraystretch}{0.92}
  \resizebox{0.6\columnwidth}{!}{%
  \begin{tabular}{@{}ll|cc|ccc@{}}
      \toprule
      \multicolumn{2}{c|}{Attention phase}
        & \multirow{2}{*}{RULER}
        & \multirow{2}{*}{LongBench}
        & \multicolumn{3}{c}{HMMT Feb. 2026} \\
      \cmidrule(lr){1-2}\cmidrule(lr){5-7}
      Prefill & Decode & & & Mean@4 & Pass@4 & Hit-cap $\downarrow$ \\
      \midrule
      Dense  & Dense  & 83.01 & 53.21 & 56.94\% & 72.22\% & 8.33\% \\
      Sparse & Dense  & 60.26 & 50.22 & 51.39\% & 72.22\% & 11.11\% \\
      Dense  & Sparse & 72.81 & 52.47 & 40.28\% & 55.56\% & 51.39\% \\
      Sparse & Sparse & 46.72 & 48.19 & 37.50\% & 50.00\% & 55.56\% \\
      \bottomrule
  \end{tabular}
  }
\end{table}

\begin{figure*}[t]
  \centering
  \includegraphics[width=\textwidth]{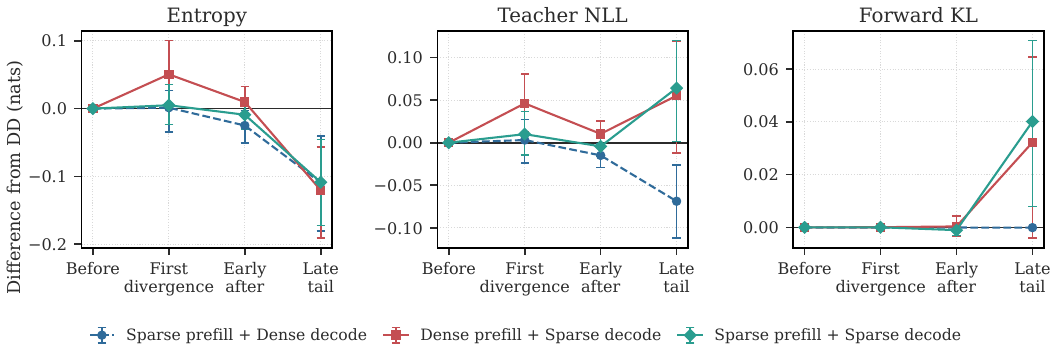}
  \caption{Trajectory changes relative to matched DD across four stages. Near
  the first divergence, DS entropy rises; later, DS and SS become lower-entropy
  while their disagreement with the dense teacher increases. Error bars are
  95\% bootstrap confidence intervals over prompt--seed pairs.}
  \label{fig:reasoning-drift}
\end{figure*}

\paragraph{Sparse Decode Drives Reasoning Degradation.}
To separate the effects of sparse prefill and sparse decode, we run the same
Qwen3-4B checkpoint with every combination of dense and sparse attention in
the two phases. DD uses dense attention for both prefill and decode; SD uses
sparse prefill and dense decode; DS uses dense prefill and sparse decode; and
SS uses sparse attention for both phases. The checkpoint and all other
settings remain unchanged.
Table~\ref{tab:phase-attribution-2x2} reports RULER and LongBench
\citep{hsieh2024ruler,bai2024longbench}, together with HMMT February 2026 from
MathArena \citep{dekoninck2026matharena}.  For HMMT, Mean@4 is generation
accuracy, Pass@4 is problem-level success, and hit-cap is the fraction reaching
the output limit. We use fixed diagnostic sets of 768 RULER examples, 240
LongBench examples, and 18 HMMT problems sampled four times.

The sensitive phase depends on the task.  RULER and LongBench are hurt more by
sparse prefill, showing that prompt-side retrieval and aggregation matter.
HMMT shows the complementary reasoning pattern: SD preserves DD Pass@4 and
raises hit-cap only from $8.33\%$ to $11.11\%$, whereas DS lowers Mean@4 from
$56.94\%$ to $40.28\%$ and raises hit-cap to $51.39\%$.
Sparse decode is therefore the main source of reasoning degradation and failed
termination.
Appendix~\ref{app:block-selector-budget-phase} extends this comparison across
fixed-budget top-$k$ and cumulative-mass top-$p$ selectors and shows that the
same phase asymmetry holds across selection rules.

\paragraph{Reasoning Drift Compounds Autoregressively.}
Trajectory-aligned comparisons reveal how reasoning drift develops.  We pair
generations by problem and seed, retain cases where DD is correct but the
corresponding sparse condition is wrong, and align each pair at its first
generated-token divergence. Figure~\ref{fig:reasoning-drift} combines three
complementary signals. Entropy measures local uncertainty, teacher NLL measures whether the dense teacher supports the generated token, and FKL measures disagreement across the full next-token distribution. Exact definitions are given in Appendix~\ref{app:trajectory-metrics}.

At the first divergence, DS entropy and teacher NLL rise, indicating an
uncertain early deviation.  The pattern
changes later: DS and SS become lower-entropy while teacher NLL and FKL rise.
The sparse model becomes more certain even as its trajectory increasingly
disagrees with the dense teacher. Section~\ref{sec:analysis-on-policy-states}
examines how these sparse states become harder to recover and where on-policy
collection improves them.

Sparse decode therefore does more than change an isolated token. A changed
token is written into the prefix, shifts later predictions, and can produce an incorrect, and hard-to-terminate trajectory. We call prefixes
visited along dense and sparse trajectories \emph{dense states} and
\emph{sparse states}, respectively. Once the two trajectories diverge, training
only on dense states no longer covers the sparse states visited at inference.
We next examine whether CE preserves enough information even on the states
where supervision is available.

\subsection{Two Requirements for Sparse Recovery}
\label{sec:prelim-ce}

CE uses one sampled target at each fixed dense state, whereas FKL directly
matches the dense next-token distribution. On our fixed training trajectories,
their logit gradients have negative inner products at $20.65\%$ of measured
positions. This diagnostic quantifies disagreement between single-token and
distribution supervision at individual states
(Appendix~\ref{app:ce-fkl-gradient}).

This local disagreement is reflected in training. In the CE recovery training, CE decreases from $0.549$ to $0.457$,
while held-out CE remains essentially unchanged ($1.750$ to $1.752$)
and held-out FKL increases from $0.208$ to $0.256$. CE therefore fits the sampled tokens without reliably preserving the dense
next-token distribution.

These results motivate dense distribution matching as the recovery training signal.
Its effectiveness also depends on where that signal is applied.
As shown in Section~\ref{sec:prelim-reasoning-drift}, sparse decode changes
subsequent prefixes through autoregressive feedback, producing an evolving
state distribution that fixed dense trajectories do not track.
These findings identify two requirements for sparse recovery:
\emph{dense distribution supervision} and \emph{sparse state coverage}.
We therefore introduce sparse on-policy distillation (\textbf{SparseOPD}),
which matches the dense teacher's next-token distribution on trajectories
generated by the current sparse student.

\section{Methodology}
\label{sec:methodology}

\subsection{Overview}

Let $T$ be a frozen dense teacher and $S_\theta$ a trainable sparse student.
Given a state $s_t=(\bm{x},\bm{y}_{<t})$, the teacher and student define
next-token distributions $p_T(\cdot\mid s_t)$ and
$p_\theta(\cdot\mid s_t)$ using dense and sparse attention, respectively.
Sparse recovery trains $p_\theta$ to preserve $p_T$ under sparse execution.

\begin{figure*}[t]
  \centering
  \includegraphics[width=\textwidth]{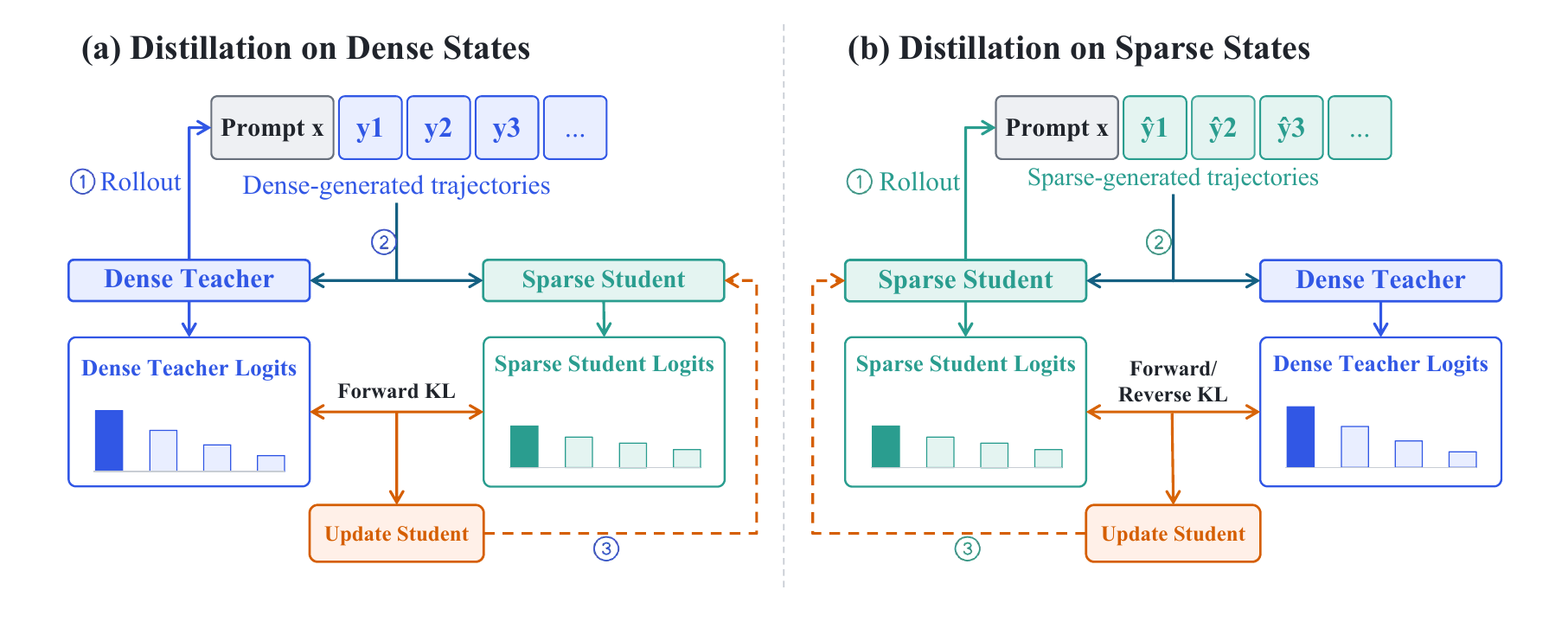}
  \caption{Dense-state distillation and SparseOPD.
  (a) standard distillation matches the dense teacher on states
  from fixed dense trajectories. (b) SparseOPD generates states
  with the current sparse student, applies dense-teacher supervision on the
  same prefixes, updates the student, and regenerates trajectories in the
  next round.}
  \label{fig:method-overview}
\end{figure*}

Each round, the sparse student generates trajectories and learns from
dense-teacher distributions evaluated on the same prefixes
(Figure~\ref{fig:method-overview}). The updated student then collects
the next round's trajectories.

\subsection{Distillation Objectives}
\label{sec:method-objectives}

We use KL divergence to transfer the dense next-token distribution. Forward
KL is
\begin{equation}
  \mathcal{L}_{\mathrm{FKL}}(s;\theta)
  = D_{\mathrm{KL}}\!\left(
      p_T(\cdot\mid s)\,\|\,p_\theta(\cdot\mid s)
    \right).
  \label{eq:method-fkl}
\end{equation}
FKL weights discrepancies by teacher probability, preserving alternatives
supported by the teacher but not selected in a sampled dense trajectory.

We also study reverse KL,
\begin{equation}
  \mathcal{L}_{\mathrm{RKL}}(s;\theta)
  = D_{\mathrm{KL}}\!\left(
      p_\theta(\cdot\mid s)\,\|\,p_T(\cdot\mid s)
    \right).
  \label{eq:method-rkl}
\end{equation}
RKL weights discrepancies by student probability, focusing the update on
student-preferred continuations that the dense teacher assigns low probability.
For both directions, we compute KL on the union of the teacher and student
top-64 tokens and aggregate the remaining vocabulary into one tail event. This
common support preserves probability mass while keeping distribution matching
tractable.

CE provides the hard-target baseline: it replaces the dense distribution with
one target token. This comparison isolates the value of distribution
supervision from the source of training states.

\subsection{SparseOPD: On-Policy Distillation}
\label{sec:method-sparseopd}

Let $d_{\mathrm{dense}}$ denote the state distribution of fixed dense
trajectories. Standard FKL minimizes
\begin{equation}
  \mathcal{L}_{\mathrm{dense\text{-}FKL}}(\theta)
  = \mathbb{E}_{s\sim d_{\mathrm{dense}}}
    \left[\mathcal{L}_{\mathrm{FKL}}(s;\theta)\right].
  \label{eq:dense-state-fkl}
\end{equation}
This objective preserves the dense distribution on dense states, but sparse
decode can visit states outside that fixed distribution.

At round $r$, the sparse student $S_{\theta_r}$ generates fresh trajectories,
defining the on-policy state distribution $d^{\mathrm{sparse}}_{\theta_r}$.
For $X\in\{\mathrm{FKL},\mathrm{RKL}\}$, the round objective is
\begin{equation}
  \mathcal{L}_{\mathrm{OPD\text{-}}X}(\theta;\theta_r)
  = \mathbb{E}_{s\sim d^{\mathrm{sparse}}_{\theta_r}}
    \left[\mathcal{L}_{X}(s;\theta)\right].
  \label{eq:sparseopd-objective}
\end{equation}
For every collected state, the teacher and student receive the same sparse
prefix. The teacher evaluates the dense next-token distribution, and the
student is updated under sparse execution with the chosen KL direction. The
next round recollects trajectories from the updated student, so the training
distribution follows the sparse policy throughout recovery. Trajectory
generation determines which states are trained, while optimization within a
round treats the collected prefixes as fixed inputs.

This construction yields OPD-FKL and OPD-RKL. We also use OPD-CE as a
hard-target control, replacing the KL target at each
sparse state with the dense teacher's most likely token. Together, CE/FKL and
OPD-CE/OPD-FKL separate the effect of distribution supervision from the effect
of training on sparse states.

\section{Experiments}
\label{sec:experiments}

\subsection{Experimental Setup}

\paragraph{Models and recovery methods.}
We evaluate Qwen3-4B, Qwen3-14B
\citep{yang2025qwen3technicalreport}, and
Ministral-3-14B-Reasoning-2512 (Ministral-3-14B)
\citep{liu2026ministral3}. Dense Ref. and Sparse Ref. share weights
and use dense causal and top-$k$ sparse attention, respectively
(Section~\ref{sec:prelim-sparse-attention}). All recovery methods
start from Sparse Ref. with the same sparse configuration.
We compare CE, FKL, OPD-FKL, and OPD-RKL, with OPD-CE included
in the Qwen3-4B ablation.

\paragraph{Training.}
All methods share a problem pool and a token mixture of 40\% reasoning,
25\% long-context replay, and 35\% code, and train for 200 optimizer
steps. CE and FKL use fixed dense-teacher trajectories; SparseOPD
refreshes sparse-student trajectories every 20 steps. Training time
is measured on one node with eight NVIDIA RTX 6000D GPUs.
Data sources, trajectory selection, and optimization settings
appear in Appendix~\ref{app:experimental-details}.

\paragraph{Evaluation.}
We evaluate AIME 2026 and HMMT February 2026 problems
from MathArena \citep{dekoninck2026matharena}, reporting Mean@8
and Pass@8 from eight generations per problem. Code evaluation
uses Pass@1 on LiveCodeBench v6 problems
\citep{jain2024livecodebench}. We also report the fraction of
generations reaching the output limit. Full evaluation protocols
appear in Appendix~\ref{app:experimental-details}.

\subsection{Main Results}
\label{sec:experiments-main-results}

\begin{table}[!t]
  \centering
  \caption{Reasoning performance across model and recovery training methods. AIME and
  HMMT report eight samples per problem. LiveCodeBench v6 reports single-sample
  Pass@1. Lower hit-cap is better; all other metrics
  are higher-is-better. Best and second-best trained methods are marked in
  \textbf{bold} and \underline{underlined}, respectively.}
  \label{tab:main-reasoning-code}
  \scriptsize
  \setlength{\tabcolsep}{4.0pt}
  \renewcommand{\arraystretch}{1.04}
  \resizebox{0.9\textwidth}{!}{%
  \begin{tabular}{l|ccc|ccc|cc}
    \toprule
    \multirow{2}{*}{Method}
      & \multicolumn{3}{c|}{AIME 2026}
      & \multicolumn{3}{c|}{HMMT Feb. 2026}
      & \multicolumn{2}{c}{LiveCodeBench v6} \\
    \cmidrule(lr){2-4}\cmidrule(lr){5-7}\cmidrule(lr){8-9}
      & Mean@8 & Pass@8 & Hit-cap $\downarrow$
      & Mean@8 & Pass@8 & Hit-cap $\downarrow$
      & Pass@1 & Hit-cap $\downarrow$ \\
    \midrule
    \multicolumn{9}{c}{\textit{Qwen3-4B}} \\
    \midrule
    \rowcolor{ReferenceRow}
    Dense Ref.
      & 63.75 & 76.67 & 10.42
      & 42.05 & 60.61 & 12.50
      & 46.86 & 5.14 \\
    \rowcolor{ReferenceRow}
    Sparse Ref.
      & 44.17 & 70.00 & 29.17
      & 27.27 & 30.30 & 45.83
      & 33.14 & 17.14 \\
    \CEOnly{}
      & 55.42 & 76.67 & 21.67
      & 30.68 & 42.42 & 38.26
      & 36.00 & 40.00 \\
    \FKL{}
      & 60.42 & 80.00 & 15.83
      & 35.23 & \underline{48.48} & 29.92
      & \underline{41.14} & 16.00 \\
    \rowcolor{OPDRow}
    \OPDFKL{}
      & \underline{62.08} & \underline{83.33} & \underline{12.92}
      & \underline{35.98} & \textbf{54.55} & \underline{25.38}
      & 40.57 & \textbf{5.71} \\
    \rowcolor{OPDRow}
    \OPDRKL{}
      & \textbf{63.33} & \textbf{86.67} & \textbf{10.42}
      & \textbf{36.74} & \textbf{54.55} & \textbf{22.35}
      & \textbf{43.43} & \underline{9.14} \\
    \midrule
    \multicolumn{9}{c}{\textit{Qwen3-14B}} \\
    \midrule
    \rowcolor{ReferenceRow}
    Dense Ref.
      & 71.67 & 86.67 & 7.92
      & 47.73 & 69.70 & 0.00
      & 57.71 & 0.57 \\
    \rowcolor{ReferenceRow}
    Sparse Ref.
      & 63.75 & 90.00 & 16.67
      & 36.74 & 63.64 & 32.20
      & 40.00 & 41.71 \\
    \CEOnly{}
      & 54.17 & 76.67 & 38.75
      & 34.47 & 51.52 & 41.67
      & 34.86 & 55.43 \\
    \FKL{}
      & 70.42 & \underline{86.67} & 11.67
      & 40.91 & \underline{57.58} & \underline{24.62}
      & 44.00 & 18.29 \\
    \rowcolor{OPDRow}
    \OPDFKL{}
      & \underline{72.08} & \textbf{93.33} & \underline{11.25}
      & \underline{43.56} & \textbf{66.67} & 28.79
      & \underline{46.86} & \underline{17.14} \\
    \rowcolor{OPDRow}
    \OPDRKL{}
      & \textbf{73.75} & \underline{86.67} & \textbf{8.75}
      & \textbf{46.59} & \textbf{66.67} & \textbf{12.12}
      & \textbf{49.14} & \textbf{14.29} \\
    \midrule
    \multicolumn{9}{c}{\textit{Ministral-3-14B}} \\
    \midrule
    \rowcolor{ReferenceRow}
    Dense Ref.
      & 72.08 & 90.00 & 5.42
      & 53.03 & 81.82 & 20.83
      & 52.57 & 6.29 \\
    \rowcolor{ReferenceRow}
    Sparse Ref.
      & 51.25 & 86.67 & 17.08
      & 37.12 & 72.73 & 32.20
      & 52.00 & 18.86 \\
    \CEOnly{}
      & 42.50 & \textbf{90.00} & 12.92
      & 33.33 & \underline{66.67} & 33.33
      & 42.86 & 27.43 \\
    \FKL{}
      & 57.50 & \underline{86.67} & \underline{10.00}
      & 40.15 & \underline{66.67} & 33.71
      & 50.86 & \underline{15.43} \\
    \rowcolor{OPDRow}
    \OPDFKL{}
      & \underline{62.08} & \textbf{90.00} & \textbf{9.17}
      & \textbf{50.38} & \underline{66.67} & \textbf{22.35}
      & \underline{54.29} & \textbf{13.71} \\
    \rowcolor{OPDRow}
    \OPDRKL{}
      & \textbf{65.00} & \textbf{90.00} & \textbf{9.17}
      & \underline{45.08} & \textbf{72.73} & \underline{27.65}
      & \textbf{57.14} & \textbf{13.71} \\
    \bottomrule
  \end{tabular}%
  }
\end{table}

Sparse attention creates a clear recovery target across all three backbones.
Sparse Ref. trails Dense Ref. by 7.92--20.83 points on AIME and
10.99--15.91 points on HMMT. Both Qwen models also lose
13.72--17.71 points on LiveCodeBench, while Ministral-3-14B reaches the
output limit more often.

Dense distribution matching is consistently stronger than hard targets.
FKL improves CE across all three benchmarks and backbones, including gains of
5.00, 4.55, and 5.14 points on Qwen3-4B AIME, HMMT, and LiveCodeBench,
and AIME gains of 16.25 and 15.00 points on the two 14B models.

On-policy sparse states improve recovery further. OPD-FKL raises AIME and
HMMT over FKL on every backbone, improves LiveCodeBench on both 14B models,
and reduces the Qwen3-4B LiveCodeBench hit-cap rate from 16.00\% to 5.71\%.
Both KL directions improve fixed-state distillation by applying dense
supervision to states visited by the sparse student.

\subsection{Dense Distributions and Sparse States Both Matter}
\label{sec:experiments-ablation}

Table~\ref{tab:main-reasoning-code} establishes the benefit of matching dense
next-token distributions on fixed dense states. To isolate the contribution
of state coverage, we retain CE supervision and collect trajectories from the
current sparse student. On Qwen3-4B, OPD-CE reaches 61.67 on AIME, 33.71 on
HMMT, and 37.71 on LiveCodeBench, improving over CE by 6.25, 3.03, and
1.71 points, respectively. Sparse-state collection therefore contributes
independently of distribution matching.

The two components are complementary: OPD-FKL improves over OPD-CE on all
three benchmarks, while OPD-RKL achieves the strongest overall results.
SparseOPD combines dense distribution supervision with states induced by the
current sparse model. Section~\ref{sec:analysis-on-policy-states} localizes
these gains to sparse states that fixed dense trajectories do not cover.
Appendix~\ref{app:recovery-objective-ablations} reports the complete component
ablation and compares two additional Qwen3-4B on-policy objectives:
\GRPO{} learns from verifier rewards on sparse-policy trajectories, while
\OPRD{} aligns their hidden representations with a frozen dense teacher.
Across these objectives, \SparseOPD{} achieves the strongest results on AIME,
HMMT, and LiveCodeBench, showing that dense output distributions provide the
most consistent recovery signal.

\subsection{SparseOPD Retains Recovery with 40\% Token Supervision}
\label{sec:experiments-lowp40}

\OPDFKL{} improves recovery by refreshing sparse-student trajectories
throughout training. This policy-dependent collection couples rollout with
optimization and adds a run-specific cost relative to fixed-state \FKL{}, whose
dense-teacher trajectories can be generated once and reused across training
seeds. Appendix~\ref{app:training-time-overhead} reports the total
wall-clock costs and their amortization across repeated runs.

We reduce this per-run cost by concentrating distribution supervision on the
most informative token positions. At each on-policy round, LowP-40 ranks the
eligible positions within every trajectory by the sparse student's sampled-token
log-probability and retains the lowest 40\%. Every prompt and trajectory remains
in the training set, and the teacher and student project vocabulary logits at
the selected positions. LowP-40 shares the complete \OPDFKL{} training contract;
Appendix~\ref{app:lowp40-implementation} gives the selection and implementation
details.

LowP-40 maintains comparable performance to full \OPDFKL{} across AIME, HMMT,
and LiveCodeBench. It reduces total recovery time from 22.70 to 19.04 hours,
corresponding to a $1.19\times$ end-to-end speedup.

\subsection{SparseOPD Improves the Quality--Speed Tradeoff}
\label{sec:experiments-efficiency}

\begin{figure}[!t]
  \centering
  \includegraphics[width=\textwidth]{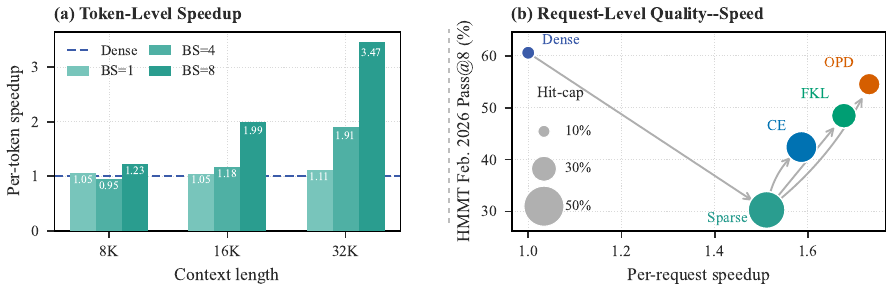}
  \caption{Efficiency under sparse execution and recovery. (a)
  measured per-token speedup of sparse execution over dense execution.
  (b) HMMT Pass@8 against measured request-level
  speedup; circle area denotes the hit-cap rate. OPD denotes OPD-FKL.}
  \label{fig:efficiency-tradeoff}
\end{figure}

Figure~\ref{fig:efficiency-tradeoff} separates per-token efficiency from the
cost of complete generations. The measured per-token gain grows with context
length and batch size, reaching $3.47\times$ at 32K with batch size 8. Sparse
execution therefore provides substantial throughput gains in the regime where
long-context attention is most expensive.

The generation quality--speed tradeoff determines how much of this gain survives at the request
level. Sparse Ref. is faster per token but produces fewer correct answers and
reaches the output limit more often. CE and FKL progressively improve the
quality--speed tradeoff. OPD achieves the strongest recovered point, reaching
54.55\% HMMT Pass@8 at a measured $1.73\times$ request-level
speedup while reducing the hit-cap rate from 45.83\% to 25.38\%. SparseOPD
therefore preserves sparse execution speed while recovering much of the
quality lost during dense-to-sparse conversion. Measurement details appear in
Appendix~\ref{app:efficiency-measurement}.

\begin{table}[!t]
  \centering
  \caption{Qwen3-4B recovery with selective supervision. LowP-40 applies
  \OPDFKL{} to the lowest-probability 40\% of eligible positions within each
  trajectory. Total wall-clock time is reported in hours. The final row reports
  quality differences and end-to-end speedup relative to full \OPDFKL{}.}
  \label{tab:lowp40-recovery}
  \scriptsize
  \setlength{\tabcolsep}{4.2pt}
  \renewcommand{\arraystretch}{1.04}
  \begin{tabular}{lrrr|r}
    \toprule
    Method
      & \shortstack{AIME\\Mean@8}
      & \shortstack{HMMT\\Mean@8}
      & \shortstack{LCB\\Pass@1}
      & \shortstack{Total wall-clock\\time (h)} \\
    \midrule
    \OPDFKL{}
      & 62.08 & 35.98 & 40.57 & 22.70 \\
    \OPDFKL{} LowP-40\%
      & 61.67 & 36.36 & 40.00 & 19.04 \\
    \midrule
    \textbf{LowP-40\% vs. \OPDFKL{}}
      & \textbf{$-0.41$}
      & \textbf{$+0.38$}
      & \textbf{$-0.57$}
      & \textbf{$1.19\times$} \\
    \bottomrule
  \end{tabular}
\end{table}

\section{Analysis}

\subsection{On-Policy Recovery Targets Sparse States and Redirects Updates}
\label{sec:analysis-on-policy-states}



Sparse trajectories exhibit three failure modes: local reasoning errors,
continued search to the output limit, and periodic repetition
(Appendix~\ref{app:sparse-trajectory-cases}). Continuing the same
sparse-generated prefix under dense and sparse execution shows that dense
attention restores natural termination only before drift stabilizes. Once an
incorrect decision or periodic tail enters the prefix, it restores neither
correctness nor convergence. Recovery must therefore cover sparse states while
drift is forming.

Cross-state replay shows that SparseOPD provides this coverage. We evaluate FKL
and OPD-FKL on the same 72 held-out HMMT dense and sparse trajectories across
four equal stages. The methods remain closely matched on dense states.
On sparse states, no gain appears in Q1; relative to FKL on fixed dense states,
OPD-FKL lowers dense-teacher FKL by $3.7\%$ in Q2, $9.9\%$ in Q3, and $14.0\%$
in Q4. On-policy gains thus emerge where sparse trajectories leave states
covered by fixed dense distillation. Detailed experiments and results
appear in
Appendix~\ref{app:sparse-trajectory-recoverability} and
Appendix~\ref{app:cross-state-recovery}.

\begin{figure}[!t]
  \centering
  \includegraphics[width=\textwidth]{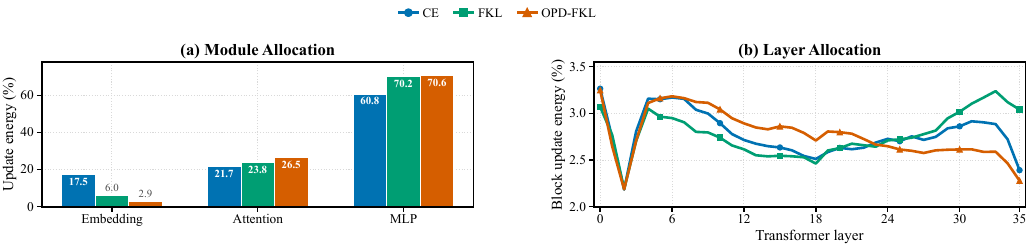}
  \caption{On-policy states redirect parameter updates on Qwen3-4B.
  (a) Final update-energy allocation across modules.
  (b) Final allocation across transformer layers. OPD-FKL assigns more update
  energy to attention and shifts fixed-state FKL's late-layer emphasis toward
  earlier and middle layers.}
  \label{fig:parameter-update-geometry}
\end{figure}

Changing the training states also redirects the parameter update. Compared
with fixed-state FKL, OPD-FKL allocates more update energy to attention and
shifts FKL's late-layer emphasis toward earlier and middle transformer layers
(Figure~\ref{fig:parameter-update-geometry}). Appendix~
\ref{app:parameter-update-geometry} provides the complete parameter-space
analysis.

\subsection{Recovery Signal Concentrates at Low-Probability, High-Entropy Tokens}
\label{sec:analysis-signal-concentration}

\OPDFKL{} applies distribution supervision across the generated response, but
the resulting recovery signal is highly concentrated. We track ten checkpoints
from steps 20--200 and rescore fresh sparse-student trajectories with the dense
teacher. For each generated position $t$, we measure the squared norm of the
FKL gradient with respect to the student logits,
$e_t=\lVert\nabla_{\mathbf z_t}\mathcal{L}_{\mathrm{FKL}}\rVert_2^2$.
The analysis covers 29,607 positions from 312 trajectories; Appendix~
\ref{app:token-signal-concentration} gives the complete protocol and the
corresponding RKL analysis.

\begin{figure}[!t]
  \centering
  \includegraphics[width=\textwidth]{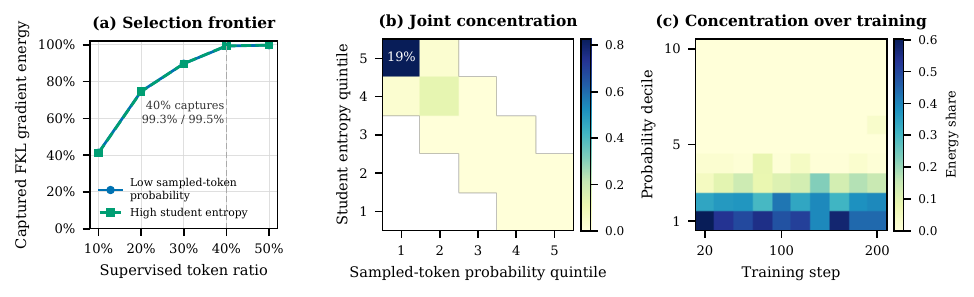}
  \caption{FKL recovery signal concentrates at low-probability, high-entropy
  token positions. (a) The lowest-probability and highest-entropy 40\% of
  positions capture approximately 99\% of FKL logit-gradient energy.
  (b) Both criteria identify a shared low-probability, high-entropy region;
  its corner cell contains approximately 19\% of positions.
  (c) Low-probability concentration persists from step 20 to 200. Energy is
  normalized within each trajectory before aggregation.}
  \label{fig:recovery-signal-concentration}
\end{figure}

The selection frontier rises sharply
(Figure~\ref{fig:recovery-signal-concentration}a). The lowest-probability 20\%
of positions capture 74.7\% of FKL logit-gradient energy, the lowest 30\%
capture 89.7\%, and the lowest 40\% capture 99.3\%. The 40\% selection exceeds
90\% at every checkpoint. Ranking by student entropy gives the same frontier:
the highest-entropy 40\% capture 99.5\%. Their joint grid concentrates in the
lowest-probability, highest-entropy corner, which contains approximately 19\%
of positions and carries most of the gradient energy
(Figure~\ref{fig:recovery-signal-concentration}b).

This structure persists throughout training: the lowest probability deciles
dominate the energy profile from step 20 to 200
(Figure~\ref{fig:recovery-signal-concentration}c). Sampled-token
log-probability therefore provides a simple selector for the same informative
positions and is already recorded during rollout. This concentration motivates
LowP-40 in Section~\ref{sec:experiments-lowp40}, which preserves recovery using
supervision at only 40\% of eligible positions.


\section{Conclusion}

This work frames dense-to-sparse conversion as an on-policy recovery problem.
SparseOPD lets a sparse model learn from its dense counterpart on the states
induced by sparse execution, while LowP-40 makes recovery more efficient by
concentrating supervision on informative token positions. Together, they
provide a practical workflow for exploring sparse attention designs from
pretrained checkpoints. Beyond sparse attention, SparseOPD suggests a broader conversion-and-recovery workflow: transform a pretrained model for a target execution, collect the states induced by that execution, and let the
original model supervise those same states. Future work can test this principle for sliding-window or
linear attention, KV-cache eviction, and adaptive depth. This perspective separates the design of an
efficient execution mechanism from the recovery procedure used to preserve model behavior, making
new deployment mechanisms easier to explore from a shared pretrained checkpoint.

\subsection*{Acknowledgments}

We want to thank all the anonymous reviewers for their valuable comments. This
work was supported by the National Natural Science Foundation of China (NSFC
No. 62622608 and 62576232).

\subsection*{AI Use Statement}

In this work, we used generative AI tools to write and debug parts of the
experimental code. Additionally, we used these tools for selected aspects of
language editing in the manuscript, and the non-text visual elements in the
left panel of Figure~1 were AI-generated.

We did not use generative AI tools to generate synthetic datasets, propose or
refine hypotheses, design or provide feedback on the research methodology or
experiments, clean or reformat datasets, interpret experimental results, or
produce any reported measurement. Tasks involving theoretical or conceptual
model development, mathematical claims or proofs, translation, and qualitative
or thematic data analysis are not applicable to this work.

We reviewed all AI-assisted work: experimental code was inspected and tested,
and edited text and visual elements were manually reviewed by the authors. We
take responsibility for the final content of this work, including text, claims,
code, figures, and other artifacts produced with the aid of generative AI.

\bibliography{reference}
\bibliographystyle{iclr2027_conference}

\clearpage
\appendix
\section{Related Work}

\subsection{Sparse Attention}

Modern sparse attention selects the KV tokens or blocks most relevant to each
query. Top-$k$ methods retain a fixed number of candidates, as in
Quest~\citep{tang2024quest}, MoBA~\citep{lu2025moba},
SeerAttention~\citep{gao2024seerattention}, Native Sparse
Attention~\citep{yuan2025nsa}, and DeepSeek Sparse
Attention~\citep{deepseek2025v32}. Top-$p$ methods allocate the budget from the
score distribution itself. Twilight introduces hierarchical top-$p$
pruning~\citep{lin2025twilight}; XAttention combines antidiagonal block scoring
with top-$p$ selection~\citep{xu2025xattention}; and Double-P performs
coarse-to-fine top-$p$ selection~\citep{ni2026doublep}. A related direction
adapts the amount of dense computation to the input. Elastic Attention assigns
attention heads to different computation modes~\citep{tang2026elastic}, while
Flux Attention makes this decision at the layer level to preserve regular
execution and measured speedups~\citep{qiu2026flux}. These methods determine
which context is retained and where sparse computation is applied. Our work
studies how the model should be trained after sparse execution is introduced.

\subsection{Recovery Training for Sparse Attention}

Sparse models are commonly adapted through continued language modeling. MoBA
trains the backbone under sparse attention~\citep{lu2025moba}, while
DeepSeek-V3.2 and Qwen3.8-Next introduce sparse components through staged
continued training~\citep{deepseek2025v32,qwen2026qwen38next}. Other methods
draw a direct training signal from dense execution. SeerAttention distills
dense attention patterns into a sparse gate~\citep{gao2024seerattention}, and
DuoAttention learns which heads require full context by matching hidden states
from dense and compressed execution~\citep{xiao2024duoattention}. DeepSeek
Sparse Attention first aligns its indexer with dense attention before sparse
training~\citep{deepseek2025v32}. SSA jointly trains full and sparse attention
and aligns their layer outputs in both directions~\citep{shen2025ssa}.

These approaches establish dense execution as an effective source of
supervision for sparse adaptation. Their alignment is computed on fixed
training sequences and primarily targets attention selection or intermediate
representations. SparseOPD matches the dense next-token distribution on
trajectories generated by the current sparse model, bringing dense supervision
to the states created by sparse execution itself.

\subsection{On-Policy Distillation}

Knowledge distillation traditionally transfers teacher predictions on a fixed
dataset~\citep{hinton2015distilling}, and sequence-level distillation trains on
fixed teacher generations~\citep{kim2016sequencekd}. MiniLLM instead optimizes
reverse KL on student generations~\citep{gu2023minillm}, while GKD lets the
student generate training sequences and then applies teacher feedback on the
resulting states~\citep{agarwal2023gkd}. Recent analyses show that effective
on-policy distillation depends on compatible teacher--student behavior and
alignment at student-visited states~\citep{li2026rethinkingopd}. OPSD constructs
an on-policy teacher from the same model by conditioning it on privileged
reasoning information~\citep{zhao2026opsd}, and OPRD extends on-policy
supervision to hidden representations~\citep{yang2026oprd}.

SparseOPD connects on-policy distillation with sparse recovery. Dense and
sparse execution begin from the same checkpoint, so they share the tokenizer,
parameters, and pretrained capabilities. Dense execution supplies the teacher
distribution, and sparse execution supplies the states that require recovery.
This pairing turns the original dense model into a naturally aligned teacher
for its sparse counterpart.

\section{Additional Analysis}

\subsection{Sparse Reasoning Drift}
\label{app:reasoning-drift-analysis}

\subsubsection{Trajectory Comparison}
\label{app:trajectory-metrics}

Figure~\ref{fig:reasoning-drift} uses paired HMMT trajectories for which DD is
correct and the corresponding sparse condition is wrong. We align each pair at
its first generated-token divergence. Let $s_t^c$ be the prompt followed by the
tokens generated before step $t$ under condition $c$, and let $y_t^c$ be the
next generated token. We evaluate both the distribution under condition $c$,
$p_c$, and the dense-teacher distribution, $p_T$, on this same prefix:
\begin{align}
  H_c(s_t^c)
  &= -\sum_v p_c(v\mid s_t^c)\log p_c(v\mid s_t^c), \\
  \operatorname{NLL}_T(s_t^c,y_t^c)
  &= -\log p_T(y_t^c\mid s_t^c).
\end{align}
Entropy measures uncertainty under condition $c$, whereas teacher NLL measures
how strongly the dense teacher supports the generated token on the same prefix.

Forward KL uses the top-64 union-tail approximation from training. Let $U_t$
be the union of the top-64 tokens under $p_c$ and $p_T$. We aggregate the
remaining vocabulary into a single tail event. The per-token metric is
\begin{align}
  \widetilde{D}_{\mathrm{FKL}}(s_t^c)
  &= \sum_{v\in U_t} p_T(v\mid s_t^c)
     \log\frac{p_T(v\mid s_t^c)}{p_c(v\mid s_t^c)} \nonumber\\
  &\quad + p_T(\overline{U}_t\mid s_t^c)
     \log\frac{p_T(\overline{U}_t\mid s_t^c)}
                   {p_c(\overline{U}_t\mid s_t^c)}.
\end{align}

Unlike teacher NLL, which scores only the generated token, FKL also captures
differences among alternatives that were not selected.

To produce Figure~\ref{fig:reasoning-drift}, we divide each trajectory into four
windows: all tokens before divergence, tokens 32 before through 128 after
divergence, the first 2,048 post-divergence tokens, and the final 2,048 tokens.
We average each metric within a trajectory and window, subtract the value from
the DD trajectory with the same prompt and seed, and then average over pairs.
Error bars are 95\% paired-bootstrap confidence intervals.

\subsubsection{High-Entropy Tokens Mark the First Divergence}
\label{app:entropy-localization}

For each sparse trajectory, we evaluate the entropy of the dense next-token
distribution at every generated state and define the highest fifth as
high-entropy states. Dense and sparse generations use the same sampling seed
and share an identical prefix before their first divergence. A different
sample therefore reflects a change in the next-token distribution, while high
entropy determines how readily that change alters the sampled continuation.

Table~\ref{tab:trajectory-entropy-rank} shows that the first divergence is
strongly concentrated in high-entropy states, especially when sparse attention
is used during decode. FKL nevertheless remains small at most of these
divergences. The two measurements capture different stages: entropy identifies
states where a small perturbation can change the sampled branch, whereas FKL
captures the distributional drift that develops after the resulting token is
written into the prefix.
\begin{table}[!t]
  \centering
  \caption{Location of the first sampled divergence on paired HMMT
  trajectories. High-entropy states are the highest-entropy fifth of states
  within each trajectory, measured under the dense teacher.}
  \label{tab:trajectory-entropy-rank}
  \small
  \setlength{\tabcolsep}{10pt}
  \begin{tabular}{lrr}
    \toprule
    Condition & Pairs &
    \shortstack{First divergence in\\high-entropy states (\%)} \\
    \midrule
    DS & 12 & 100.0 \\
    SS & 15 & 93.3 \\
    \bottomrule
  \end{tabular}
\end{table}

\subsubsection{Finite Dense Corrections Do Not Restore Sparse Decode}
\label{app:recovery-horizon}
We test whether correcting the trajectory at its first divergence is enough to
restore sparse decode. For each DS and SS HMMT reasoning trajectory, we create
two versions. One follows the dense run for 1, 4, 16, or 64 tokens after the
first divergence; the other follows the original sparse run for the same
number of tokens. Both then resume sparse decode with the same random seed.
All forced spans end before the answer and EOS.

Table~\ref{tab:recovery-horizon} reports trajectories whose first divergence
occurs at a high-entropy token. A positive value means that following the dense
run produces more correct answers than following the original sparse run; a
negative value means fewer.

\begin{table}[!t]
  \centering
  \caption{Finite correction on HMMT reasoning trajectories whose first
  divergence occurs at a high-entropy token. The table includes six DS and
  eight SS trajectory pairs. Each entry is the change in correct answers after
  following dense rather than sparse tokens; positive values favor the dense
  correction.}
  \label{tab:recovery-horizon}
  \small
  \setlength{\tabcolsep}{6pt}
  \begin{tabular}{@{}lcc@{}}
    \toprule
    Correction length & DS & SS \\
    \midrule
    1  & $-1$ & $\phantom{-}0$ \\
    4  & $+1$ & $-2$ \\
    16 & $+1$ & $-1$ \\
    64 & $-1$ & $\phantom{-}0$ \\
    \bottomrule
  \end{tabular}
\end{table}

No correction length improves correctness consistently across DS and SS. Once
sparse decode resumes, the two versions usually diverge again at the next
token, even after a 64-token correction. A finite dense correction therefore
does not keep the trajectories aligned.

\subsubsection{Sparse Trajectory Outcomes}
\label{app:sparse-trajectory-outcomes}

We inspect paired Dense Ref. and Sparse Ref. trajectories from AIME, HMMT, and
LiveCodeBench. Sparse failures follow three patterns. A local
decision can change while the remainder of the reasoning stays coherent and
terminates with a wrong answer. Other trajectories continue exploring new
derivations until the output limit, even after producing a plausible answer.
A smaller group enters periodic repetition.

\subsubsection{Case Study}
\label{app:sparse-trajectory-cases}

Figures~\ref{fig:sparse-case-local}--\ref{fig:sparse-case-periodic} present
three examples from each failure pattern. Each example shows the question and
the reasoning around the decisive difference. Dense Ref. and Sparse Ref. share
the same weights and differ only in attention execution.

\begin{figure*}[t]
  \centering
  \begin{AcademicBox}[Case 1: Counting Error (AIME 2026, Problem 4)]
    \footnotesize
    \setlength{\parindent}{0pt}

    \textbf{Question.} How many integers at most $100$ can be written as
    $a+b+ab$ for distinct positive integers $a$ and $b$?
    \vspace{3pt}\hrule\vspace{3pt}

    \textbf{\textcolor{QwenBlue}{Dense Ref. (Correct).}}
    ``$n+1=xy$. There are $73$ composite numbers in $[6,101]$; excluding the
    prime squares $9,25,49$ gives $73-3=\boxed{70}$.''
    \vspace{3pt}\hrule\vspace{3pt}

    \textbf{\textcolor{FKLGreen}{Sparse Ref. (Incorrect).}}
    The trajectory uses the same factorization but writes: ``The total number
    of primes from $2$ to $101$ is $25$, so there are $75$ composite numbers.
    Excluding $4,9,25,49$ gives $75-4=\boxed{71}$.'' The single counting error
    is carried through an otherwise coherent solution.
  \end{AcademicBox}

  \vspace{5pt}
  \begin{AcademicBox}[Case 2: Wrong Geometric Branch (HMMT Feb. 2026, Problem 22)]
    \footnotesize
    \setlength{\parindent}{0pt}

    \textbf{Question.} A convex pentagon $HORSE$ satisfies
    $\angle EHO=\angle ORS=\angle SEH=90^\circ$,
    $\angle HOR=\angle RSE=135^\circ$, $HO=20$, $SE=26$, and $OS=10$.
    Find its area.
    \vspace{3pt}\hrule\vspace{3pt}

    \textbf{\textcolor{QwenBlue}{Dense Ref. (Correct).}}
    With $H=(0,0)$, $O=(20,0)$, $S=(26,8)$, and $E=(0,8)$, the convex branch
    gives $R=(27,7)$. The shoelace formula then gives area $\boxed{191}$.
    \vspace{3pt}\hrule\vspace{3pt}

    \textbf{\textcolor{FKLGreen}{Sparse Ref. (Incorrect).}}
    From $(x-20)^2=y^2$, the trajectory chooses the opposite branch and sets
    $R=(19,1)$. It consistently applies the shoelace formula to these
    coordinates and returns $\boxed{177}$.
  \end{AcademicBox}

  \vspace{5pt}
  \begin{AcademicBox}[Case 3: Missing Circular Boundary (LiveCodeBench 3750)]
    \footnotesize
    \setlength{\parindent}{0pt}

    \textbf{Question.} For each queried position in a circular array, return
    the minimum distance to another position containing the same value, or
    $-1$ if no such position exists.
    \vspace{3pt}\hrule\vspace{3pt}

    \textbf{\textcolor{QwenBlue}{Dense Ref. (Correct).}}
    The solution stores sorted positions for each value and checks the previous
    and next positions together with the first and last positions. It evaluates
    each candidate using $\min(|i-j|,n-|i-j|)$.
    \vspace{3pt}\hrule\vspace{3pt}

    \textbf{\textcolor{FKLGreen}{Sparse Ref. (Incorrect).}}
    When the query is the first occurrence, the candidate set includes the
    query itself and the next occurrence but can omit the last occurrence.
    The code therefore misses the nearest neighbor across the circular
    boundary, despite using the correct binary-search structure.
  \end{AcademicBox}
  \caption{Local decision errors. Sparse execution preserves the high-level
  solution but changes one count, geometric branch, or boundary condition;
  the remaining trajectory stays coherent and terminates normally.}
  \label{fig:sparse-case-local}
\end{figure*}

\begin{figure*}[t]
  \centering
  \begin{AcademicBox}[Case 4: Unresolved Enumeration (AIME 2026, Problem 7)]
    \footnotesize
    \setlength{\parindent}{0pt}

    \textbf{Question.} How many permutations $\pi$ of
    $\{1,2,3,4,5,6\}$ satisfy $\pi^6(a)=a$ for every element $a$?
    \vspace{3pt}\hrule\vspace{3pt}

    \textbf{\textcolor{QwenBlue}{Dense Ref. (Correct).}}
    The valid cycle lengths are $1,2,3,$ and $6$. Enumerating the eight valid
    cycle types gives counts $120,40,120,40,15,45,15,1$, whose sum is
    $\boxed{396}$.
    \vspace{3pt}\hrule\vspace{3pt}

    \textbf{\textcolor{FKLGreen}{Sparse Ref. (Incorrect).}}
    The trajectory switches to an exponential generating function, obtains
    $491/720$, notices that it conflicts with its manual count, and repeatedly
    restarts the coefficient calculation: ``Clearly, there is a problem.
    Where is the mistake? \ldots{} perhaps the generating function is
    \ldots{}'' It continues debugging until the output limit.
  \end{AcademicBox}

  \vspace{5pt}
  \begin{AcademicBox}[Case 5: Correct Candidate without Termination (HMMT Feb. 2026, Problem 32)]
    \footnotesize
    \setlength{\parindent}{0pt}

    \textbf{Question.} Complex numbers $\alpha$ and $\beta$ satisfy
    $|\alpha|=|\beta|=M$ and
    $\alpha\beta+\alpha+\beta+100=0$. Find all possible values of $M$.
    \vspace{3pt}\hrule\vspace{3pt}

    \textbf{\textcolor{QwenBlue}{Dense Ref. (Correct).}}
    ``$(\alpha+1)(\beta+1)=-99$. The equal-modulus constraint gives
    $M^2=100$, hence the only possible value is $\boxed{10}$.''
    \vspace{3pt}\hrule\vspace{3pt}

    \textbf{\textcolor{FKLGreen}{Sparse Ref. (Incorrect).}}
    The trajectory also reaches $M=10$, but does not commit: ``Earlier
    analysis suggested an interval. Let me re-express the original equation.
    \ldots{} Let me try $M=9.9$. \ldots{} Let me try $M=9.99$. \ldots{}''
    It continues considering new parameterizations until the output limit.
  \end{AcademicBox}

  \vspace{5pt}
  \begin{AcademicBox}[Case 6: Recurrence Debugging without Convergence (LiveCodeBench ABC399 F)]
    \footnotesize
    \setlength{\parindent}{0pt}

    \textbf{Question.} Given an array $A$ and $K\leq10$, compute modulo
    $998244353$ the sum of the $K$-th powers of all subarray sums.
    \vspace{3pt}\hrule\vspace{3pt}

    \textbf{\textcolor{QwenBlue}{Dense Ref. (Correct).}}
    Let $S_r$ be the prefix sum. Expanding
    $(S_r-S_l)^K$ and maintaining prefix sums of $S_l^i$ yields an
    $O(NK)$ algorithm, which the trajectory verifies on a small example before
    emitting complete code.
    \vspace{3pt}\hrule\vspace{3pt}

    \textbf{\textcolor{FKLGreen}{Sparse Ref. (Incorrect).}}
    A candidate recurrence gives $41$ where the example requires $49$. The
    trajectory identifies one missing multiplicity, revises the formula, then
    returns to the same discrepancy: ``Thus, there is a mistake in the code's
    logic. But why? \ldots{} The correct recurrence is \ldots{}'' The analysis
    keeps changing but never reaches executable code before the output limit.
  \end{AcademicBox}
  \caption{Non-terminating search. Sparse trajectories continue producing new
  calculations and revisions, sometimes after reaching the correct candidate,
  but fail to commit to a final answer or program.}
  \label{fig:sparse-case-search}
\end{figure*}

\begin{figure*}[t]
  \centering
  \begin{AcademicBox}[Case 7: Proposition-Level Loop (AIME 2026, Problem 7)]
    \footnotesize
    \setlength{\parindent}{0pt}

    \textbf{Question.} How many permutations $\pi$ of
    $\{1,2,3,4,5,6\}$ satisfy $\pi^6(a)=a$ for every element $a$?
    \vspace{3pt}\hrule\vspace{3pt}

    \textbf{\textcolor{QwenBlue}{Dense Ref. (Correct).}}
    The trajectory enumerates every valid cycle type, sums their counts, and
    returns $\boxed{396}$.
    \vspace{3pt}\hrule\vspace{3pt}

    \textbf{\textcolor{FKLGreen}{Sparse Ref. (Incorrect).}}
    After a long valid discussion of cycle decompositions, the continuation
    enters the loop: ``a 4-cycle $(1\ 2\ 3\ 4)$ and a transposition
    $(4\ 5)$? No, it's a 4-cycle \ldots{}'' The same proposition repeats until
    the output limit.
  \end{AcademicBox}

  \vspace{5pt}
  \begin{AcademicBox}[Case 8: Numeric Absorbing State (HMMT Feb. 2026, Problem 3)]
    \footnotesize
    \setlength{\parindent}{0pt}

    \textbf{Question.} Find the sum of all positive integers $n$ that have at
    least six positive divisors and whose sixth-largest divisor is $6$.
    \vspace{3pt}\hrule\vspace{3pt}

    \textbf{\textcolor{QwenBlue}{Dense Ref. (Correct).}}
    The divisors of $48$ in descending order are
    $48,24,16,12,8,6,4,3,2,1$, so the sixth-largest is $6$. The trajectory
    excludes the remaining candidates and returns $\boxed{48}$.
    \vspace{3pt}\hrule\vspace{3pt}

    \textbf{\textcolor{FKLGreen}{Sparse Ref. (Incorrect).}}
    After an extended divisor analysis, the continuation collapses to
    ``$480,480,480,480,\ldots$'' and emits the same value until the output
    limit.
  \end{AcademicBox}

  \vspace{5pt}
  \begin{AcademicBox}[Case 9: Repeated Code Commentary (LiveCodeBench 3805)]
    \footnotesize
    \setlength{\parindent}{0pt}

    \textbf{Question.} Given a binary string, perform at most one trade between
    surrounded runs of ones and zeros to maximize the number of active
    positions.
    \vspace{3pt}\hrule\vspace{3pt}

    \textbf{\textcolor{QwenBlue}{Dense Ref. (Correct).}}
    The solution run-length encodes the string. For each interior one-run, it
    adds the lengths of the adjacent zero-runs and returns the original number
    of ones plus the largest gain.
    \vspace{3pt}\hrule\vspace{3pt}

    \textbf{\textcolor{FKLGreen}{Sparse Ref. (Incorrect).}}
    The generated program enters a comment loop: ``iterate over all runs
    \ldots{} but this is not correct \ldots{} for the purpose of this example,
    we can assume that there is one run \ldots{}'' The same block is copied
    repeatedly until the output limit.
  \end{AcademicBox}
  \caption{Periodic repetition. After a substantial prefix, the continuation
  enters a stable loop over a proposition, number, or code-comment block and
  repeats it until the output limit. Ellipses omit repeated text.}
  \label{fig:sparse-case-periodic}
\end{figure*}

\clearpage

\subsubsection{Sparse-State Recoverability}
\label{app:sparse-trajectory-recoverability}

We test recoverability using 12 sparse-generated prefixes: three from each
failure pattern and three both-correct controls. Each prefix is continued with
two new seeds under dense and sparse execution, while keeping the prompt,
prefix, sampling parameters, and remaining output budget fixed.
Table~\ref{tab:sparse-trajectory-recoverability} reports the resulting 24
matched continuation pairs.

\begin{table}[!t]
  \centering
  \caption{Continuing the same sparse-generated prefix under dense or sparse
  execution. Each category contains three prefixes and two new seeds per
  prefix. Correct and hit-cap report percentages over the six matched
  continuations in each row.}
  \label{tab:sparse-trajectory-recoverability}
  \footnotesize
  \setlength{\tabcolsep}{4pt}
  \begin{tabular}{@{}lrrrrr@{}}
    \toprule
    & & \multicolumn{2}{c}{Correct (\%)}
      & \multicolumn{2}{c}{Hit-cap (\%)} \\
    Prefix category & Pairs & Dense & Sparse & Dense & Sparse \\
    \midrule
    Both-correct control & 6 & 100.0 & 100.0 & 0.0 & 0.0 \\
    Wrong decision & 6 & 33.3 & 33.3 & 0.0 & 0.0 \\
    Non-periodic search & 6 & 50.0 & 66.7 & 16.7 & 50.0 \\
    Periodic repetition & 6 & 0.0 & 16.7 & 100.0 & 100.0 \\
    \bottomrule
  \end{tabular}
\end{table}

Both executions preserve correctness and termination on every control pair.
For non-periodic continuations, dense execution reaches the output limit once,
compared with three times under sparse execution. Once a wrong decision has
entered the prefix, dense execution does not improve correctness. At
periodic-loop entry, every continuation reaches the output limit under both
modes. Dense execution can restore termination before drift stabilizes, while
later prefixes carry the failure forward independently of the current
attention mode.

\subsubsection{Cross-State Recovery}
\label{app:cross-state-recovery}

We isolate the effect of state coverage using the 72 paired DD and SS HMMT
trajectories from the phase analysis. The generated tokens remain fixed. We
evaluate the FKL and OPD-FKL checkpoints under sparse execution on every
prefix, using the frozen dense model as teacher, and divide each trajectory
into four equal stages. Each stage is averaged within a trajectory before
aggregation across the 72 pairs.

\begin{table}[!t]
  \centering
  \caption{Dense-teacher FKL on fixed HMMT trajectories. DD and SS identify
  the source of each fixed prefix. Positive relative reductions indicate lower
  FKL under OPD-FKL. The interaction subtracts the OPD-FKL gain on DD from its
  gain on SS; intervals are paired-bootstrap 95\% confidence intervals.}
  \label{tab:cross-state-recovery}
  \footnotesize
  \setlength{\tabcolsep}{5pt}
  \begin{tabular}{@{}llrrrr@{}}
    \toprule
    State source & Checkpoint & Q1 & Q2 & Q3 & Q4 \\
    \midrule
    DD & FKL & 0.00828 & 0.01526 & 0.02623 & 0.03390 \\
    DD & OPD-FKL & 0.00894 & 0.01584 & 0.02697 & 0.03396 \\
    \addlinespace
    SS & FKL & 0.00888 & 0.02033 & 0.03425 & 0.04520 \\
    SS & OPD-FKL & 0.00927 & 0.01957 & 0.03086 & 0.03886 \\
    SS & Relative reduction (\%) & $-4.4$ & $3.7$ & $9.9$ & $14.0$ \\
    \bottomrule
  \end{tabular}

  \vspace{0.5em}
  \textit{Paired sparse-state interaction}\\[-0.2em]
  \begin{tabular}{@{}lrrrr@{}}
    \toprule
    & Q1 & Q2 & Q3 & Q4 \\
    \midrule
    Estimate & 0.00028 & 0.00134 & 0.00413 & 0.00640 \\
    95\% CI lower & 0.00008 & 0.00092 & 0.00325 & 0.00501 \\
    95\% CI upper & 0.00049 & 0.00177 & 0.00504 & 0.00776 \\
    \bottomrule
  \end{tabular}
\end{table}

FKL and OPD-FKL remain closely matched on dense states. Their behavior
separates as sparse trajectories progress: OPD-FKL reduces dense-teacher FKL by
$3.7\%$, $9.9\%$, and $14.0\%$ over Q2--Q4. The paired state-source
interaction grows over the same stages, localizing the benefit of on-policy
collection to states reached along sparse trajectories.

\FloatBarrier
\subsection{Sparse Degradation Across Selection Rules}
\label{app:block-selector-budget-phase}

We repeat the prefill--decode attribution experiment with fixed-budget
Block-Top-$k$ and cumulative-mass Block-Top-$p$ attention. The Block-Top-$k$
grid retains 2K, 4K, or 8K KV tokens. The Block-Top-$p$ grid uses
$p\in\{0.7,0.8,0.9\}$ with router temperature $0.1$. Every condition uses the
same Qwen3-4B checkpoint, prompts, sample identifiers, generation seeds, and
scorers as the Preliminary experiment. Tables~\ref{tab:selector-phase-long-context}
and~\ref{tab:selector-phase-hmmt} report the complete results.

\begin{table}[H]
  \centering
  \caption{Block-selector and phase attribution on the frozen RULER and
  LongBench diagnostic sets. The shared DD scores are 83.01 on RULER and 53.21
  on LongBench. Higher is better.}
  \label{tab:selector-phase-long-context}
  \scriptsize
  \setlength{\tabcolsep}{5.5pt}
  \renewcommand{\arraystretch}{0.94}
  \begin{tabular}{@{}lrrr|rrr@{}}
    \toprule
    & \multicolumn{3}{c|}{RULER} & \multicolumn{3}{c}{LongBench} \\
    Selector & SD & DS & SS & SD & DS & SS \\
    \midrule
    Top-$k$ 2K & 49.39 & 62.61 & 33.98 & 43.55 & 51.76 & 38.75 \\
    \textbf{Top-$k$ 4K} & 60.26 & 72.81 & 46.72 & 50.22 & 52.47 & 48.19 \\
    Top-$k$ 8K & 70.79 & 79.45 & 63.79 & 53.31 & 52.57 & 52.84 \\
    \addlinespace
    Top-$p$ 0.7 & 46.69 & 71.00 & 42.21 & 21.61 & 49.54 & 18.86 \\
    \textbf{Top-$p$ 0.8} & 63.13 & 79.79 & 60.89 & 32.28 & 52.29 & 30.79 \\
    Top-$p$ 0.9 & 75.01 & 85.48 & 75.26 & 43.14 & 52.71 & 42.91 \\
    \bottomrule
  \end{tabular}
\end{table}

\begin{table}[H]
  \centering
  \caption{Block-selector and phase attribution on the frozen HMMT February
  2026 diagnostic set ($18\times4$). The shared DD baseline is 56.94 Mean@4,
  72.22 Pass@4, and 8.33 hit-cap. All values are percentages.}
  \label{tab:selector-phase-hmmt}
  \scriptsize
  \setlength{\tabcolsep}{3.4pt}
  \renewcommand{\arraystretch}{0.94}
  \resizebox{\textwidth}{!}{%
  \begin{tabular}{@{}lrrr|rrr|rrr@{}}
    \toprule
    & \multicolumn{3}{c|}{Sparse prefill, dense decode (SD)}
    & \multicolumn{3}{c|}{Dense prefill, sparse decode (DS)}
    & \multicolumn{3}{c}{Sparse prefill, sparse decode (SS)} \\
    Selector & Mean@4 & Pass@4 & Hit-cap & Mean@4 & Pass@4 & Hit-cap
      & Mean@4 & Pass@4 & Hit-cap \\
    \midrule
    Top-$k$ 2K & 51.39 & 72.22 & 11.11 & 31.94 & 33.33 & 61.11 & 30.56 & 38.89 & 65.28 \\
    \textbf{Top-$k$ 4K} & 51.39 & 72.22 & 11.11 & 40.28 & 55.56 & 51.39 & 37.50 & 50.00 & 55.56 \\
    Top-$k$ 8K & 51.39 & 72.22 & 11.11 & 56.94 & 72.22 & 22.22 & 50.00 & 66.67 & 20.83 \\
    \addlinespace
    Top-$p$ 0.7 & 51.39 & 72.22 & 11.11 & 23.61 & 38.89 & 59.72 & 23.61 & 38.89 & 48.61 \\
    \textbf{Top-$p$ 0.8} & 51.39 & 72.22 & 11.11 & 31.94 & 44.44 & 30.56 & 34.72 & 44.44 & 36.11 \\
    Top-$p$ 0.9 & 52.78 & 77.78 & 11.11 & 43.06 & 61.11 & 27.78 & 41.67 & 55.56 & 29.17 \\
    \bottomrule
  \end{tabular}%
  }
\end{table}

Both selector families reproduce the same phase pattern. Sparse prefill causes
the larger loss on RULER and LongBench, while HMMT degradation concentrates in
sparse decode. Smaller budgets provide too little context: Top-$k$ 2K and
Top-$p$ 0.7 produce the weakest SS results across the three benchmarks. Larger
budgets recover quality while retaining many causal blocks; at 32K, Top-$k$ 8K
retains $44.04\%$ and Top-$p$ 0.9 retains $67.62\%$. We therefore select
Top-$k$ 4K and Top-$p$ 0.8 as the balanced settings for post-training.

Top-$p$ 0.8 dynamically expands its KV span with context length. It retains an
average of 1.21K, 2.22K, 4.32K, and 8.01K KV tokens at 4K, 8K, 16K, and 32K,
respectively. Its receptive field consequently exceeds the fixed Top-$k$ 4K
budget on longer contexts while preserving stronger sparsity on shorter ones.

\FloatBarrier
\subsection{CE and FKL Gradient Alignment}
\label{app:ce-fkl-gradient}

A hard target reduces the dense next-token distribution to one sampled
outcome. We compare sample-specific CE gradients with distribution-matching
gradients at the same dense state. Let
$p_T(\cdot\mid s)$ and $p_\theta(\cdot\mid s)$ denote the dense and sparse
next-token distributions, and let $y$ be the token sampled along the dense
trajectory. Their gradients with respect to the student logits are
\begin{equation}
  \bm{g}_{\mathrm{CE}}
  = p_\theta-\bm{e}_{y},
  \qquad
  \bm{g}_{\mathrm{FKL}}
  = p_\theta-p_T,
  \label{eq:ce-fkl-logit-gradients}
\end{equation}
where $\bm{e}_{y}$ is the one-hot distribution for the sampled dense token.
Unlike FKL, CE contains no information about the probabilities assigned to
alternative continuations.

We measure alignment using the cosine similarity between the two gradients and
define a local conflict when
\begin{equation}
  \bm{g}_{\mathrm{CE}}^\top
  \bm{g}_{\mathrm{FKL}} < 0.
  \label{eq:ce-fkl-gradient-conflict}
\end{equation}
A conflict means that the CE update locally increases FKL to the dense model.
Across $727{,}857$ supervised tokens, the mean gradient cosine is $0.537$.
The two updates nevertheless conflict on $150{,}330$ tokens, corresponding to
$20.65\%$ of the evaluated positions.

The sampled dense token need not be the teacher's most likely continuation.
We measure its relative support using the teacher margin
\begin{equation}
  m_T(s,y)
  =
  \log p_T(y\mid s)
  -
  \max_{v\neq y}\log p_T(v\mid s).
  \label{eq:teacher-sampled-token-margin}
\end{equation}
When $m_T<-2$, the teacher's preferred alternative is more than seven times as
likely as the sampled token. The gradient conflict rate in this region reaches
approximately $83\%$, compared with approximately $9\%$ when $m_T\geq4$.
Local conflict is therefore concentrated where the sampled token represents
the dense distribution least faithfully.

The positive average alignment explains why CE can learn useful behavior from
dense trajectories. The local conflicts explain why fitting one sampled token
does not reliably preserve the dense next-token distribution. Even when
$p_\theta=p_T$, FKL has reached its optimum while the single-sample CE gradient
continues to sharpen the sampled token. The endpoint comparisons in
Section~\ref{sec:experiments} show how this difference affects sparse recovery.

\FloatBarrier
\subsection{Ablations of Recovery Supervision and State Coverage}
\label{app:recovery-objective-ablations}

Table~\ref{tab:ablation-recovery-components} separates the contributions of
dense distribution supervision and on-policy state coverage on Qwen3-4B.

\begin{table}[!t]
  \centering
  \caption{Ablating training states and objectives on Qwen3-4B. AIME and HMMT
  report Mean@8; LiveCodeBench v6 reports Pass@1. Best and second-best methods
  are marked in \textbf{bold} and \underline{underlined}, respectively.}
  \label{tab:ablation-recovery-components}
  \small
  \setlength{\tabcolsep}{6pt}
  \renewcommand{\arraystretch}{1.04}
  \begin{tabular}{lcc|ccc}
    \toprule
    Method & States & Objective & AIME & HMMT & LiveCodeBench \\
    \midrule
    \CEOnly{} & Dense & CE & 55.42 & 30.68 & 36.00 \\
    \FKL{} & Dense & FKL & 60.42 & 35.23 & \underline{41.14} \\
    \rowcolor{OPDRow}
    \OPDCE{} & Sparse & CE & 61.67 & 33.71 & 37.71 \\
    \rowcolor{OPDRow}
    \OPDFKL{} & Sparse & FKL
      & \underline{62.08} & \underline{35.98} & 40.57 \\
    \rowcolor{OPDRow}
    \OPDRKL{} & Sparse & RKL
      & \textbf{63.33} & \textbf{36.74} & \textbf{43.43} \\
    \bottomrule
  \end{tabular}
\end{table}

\subsubsection{Alternative On-Policy Objectives}
\label{app:alternative-on-policy-objectives}

We use two additional Qwen3-4B baselines to separate on-policy state coverage
from the source and form of supervision. \GRPO{} learns from verifier rewards
on fresh sparse-policy trajectories \citep{shao2024deepseekmath}. \OPRD{}
evaluates the frozen dense teacher on sparse-policy trajectories and aligns
their hidden representations \citep{yang2026oprd}. Both baselines begin from
the same Sparse Ref. common-start checkpoint and train for 200 optimizer steps.
Table~\ref{tab:alternative-on-policy-objectives} reports the full comparison.

\begin{table}[H]
  \centering
  \caption{Alternative on-policy objectives on Qwen3-4B. AIME and HMMT
  report eight samples per problem; LiveCodeBench v6 reports greedy Pass@1.
  Lower hit-cap is better; all other metrics are higher-is-better. Best and
  second-best trained methods are marked in \textbf{bold} and
  \underline{underlined}, respectively.}
  \label{tab:alternative-on-policy-objectives}
  \scriptsize
  \setlength{\tabcolsep}{4.0pt}
  \renewcommand{\arraystretch}{1.04}
  \resizebox{\textwidth}{!}{%
  \begin{tabular}{l|ccc|ccc|cc}
    \toprule
    \multirow{2}{*}{Method}
      & \multicolumn{3}{c|}{AIME 2026, $30\times8$ (\%)}
      & \multicolumn{3}{c|}{HMMT Feb. 2026, $33\times8$ (\%)}
      & \multicolumn{2}{c}{LiveCodeBench v6, $175\times1$ (\%)} \\
    \cmidrule(lr){2-4}\cmidrule(lr){5-7}\cmidrule(lr){8-9}
      & Mean@8 & Pass@8 & Hit-cap $\downarrow$
      & Mean@8 & Pass@8 & Hit-cap $\downarrow$
      & Pass@1 & Hit-cap $\downarrow$ \\
    \midrule
    \rowcolor{ReferenceRow}
    Dense Ref.
      & 63.75 & 76.67 & 10.42
      & 42.05 & 60.61 & 12.50
      & 46.86 & 5.14 \\
    \rowcolor{ReferenceRow}
    Sparse Ref.
      & 44.17 & 70.00 & 29.17
      & 27.27 & 30.30 & 45.83
      & 33.14 & 17.14 \\
    \GRPO{}
      & 38.75 & 63.33 & 31.25
      & 24.24 & \underline{45.45} & 42.42
      & 28.57 & 60.57 \\
    \OPRD{}
      & \underline{62.08} & 80.00 & \textbf{10.00}
      & \underline{35.98} & \underline{45.45} & \textbf{21.21}
      & 37.71 & 46.29 \\
    \rowcolor{OPDRow}
    \OPDFKL{}
      & \underline{62.08} & \underline{83.33} & 12.92
      & \underline{35.98} & \textbf{54.55} & 25.38
      & \underline{40.57} & \textbf{5.71} \\
    \rowcolor{OPDRow}
    \OPDRKL{}
      & \textbf{63.33} & \textbf{86.67} & \underline{10.42}
      & \textbf{36.74} & \textbf{54.55} & \underline{22.35}
      & \textbf{43.43} & \underline{9.14} \\
    \bottomrule
  \end{tabular}%
  }
\end{table}

\GRPO{} falls below Sparse Ref. by 5.42 points on AIME, 3.03 points on HMMT,
and 4.57 points on LiveCodeBench. Under the matched 200-step budget, on-policy
sparse-state training with verifier rewards does not recover the capability
lost under sparse execution. Dense-teacher representation supervision provides
a much stronger signal: \OPRD{} exceeds \GRPO{} by 23.33, 11.74, and 9.14
points on the three benchmarks.

\OPRD{} matches \OPDFKL{} on AIME and HMMT Mean@8, showing that hidden-state
alignment provides a strong reasoning signal. Output-distribution supervision
is more consistent on code: \OPDFKL{} raises LiveCodeBench Pass@1 from
37.71\% to 40.57\% and reduces hit-cap from 46.29\% to 5.71\%. \OPDRKL{}
achieves the strongest primary score on all three benchmarks. Dense teacher
supervision drives recovery, and output distributions provide the most
reliable signal across reasoning and code.

\subsection{Long-Context Tasks Separate Recovery from Selection}
\label{app:block-selection-attribution}

Long-context benchmarks test distinct sparse capabilities. LongBench
\citep{bai2024longbench} combines long-input understanding and generation,
making it sensitive to sparse decode drift. RULER \citep{hsieh2024ruler} is a
synthetic retrieval benchmark with answer-relevant information in the prompt,
making prefill selection central.

\begin{table}[!t]
  \centering
  \caption{Long-context performance on Qwen3-4B. RULER is reported by context
  length, and LongBench is grouped by task category. Best and second-best
  trained methods are marked in \textbf{bold} and \underline{underlined},
  respectively.}
  \label{tab:analysis-long-context}
  \scriptsize
  \setlength{\tabcolsep}{3.1pt}
  \renewcommand{\arraystretch}{1.04}
  \resizebox{\textwidth}{!}{%
  \begin{tabular}{l|cccc|ccccccc}
    \toprule
    \multirow{2}{*}{Method}
      & \multicolumn{4}{c|}{RULER}
      & \multicolumn{7}{c}{LongBench} \\
    \cmidrule(lr){2-5}\cmidrule(lr){6-12}
      & 8K & 16K & 32K & Avg.
      & S-Doc QA & M-Doc QA & Summ. & In-Context & Synthetic & Code & Avg. \\
    \midrule
    \rowcolor{ReferenceRow}
    Dense Ref.
      & 72.68 & 77.58 & 73.34 & 74.53
      & 47.74 & 40.42 & 24.47 & 62.88 & 66.13 & 51.22 & 47.75 \\
    \rowcolor{ReferenceRow}
    Sparse Ref.
      & 73.31 & 56.18 & 40.52 & 56.67
      & 33.38 & 31.88 & 24.67 & 58.61 & 9.17 & 51.29 & 34.49 \\
    \CEOnly{}
      & 75.80 & 57.83 & \underline{42.31} & 58.64
      & 39.30 & 34.10 & 15.37 & 35.83 & 38.33 & 8.86 & 30.05 \\
    \FKL{}
      & 76.09 & 55.64 & 40.77 & 57.50
      & 40.80 & \underline{35.17} & \underline{24.26}
      & \underline{59.59} & \underline{57.96} & \textbf{54.52}
      & \underline{43.91}\\
    \rowcolor{OPDRow}
    \OPDFKL{}
      & \textbf{78.94} & \textbf{61.08} & \textbf{44.43} & \textbf{61.48}
      & \textbf{41.98} & \textbf{36.66} & 24.03
      & 59.40 & \textbf{59.68} & 51.93 & \textbf{44.34} \\
    \rowcolor{OPDRow}
    \OPDRKL{}
      & \underline{76.79} & \underline{58.03} & 41.89 & \underline{58.90}
      & \underline{41.84} & 34.54 & \textbf{24.56}
      & \textbf{60.11} & 57.08 & \underline{52.13} & 43.79\\
    \bottomrule
  \end{tabular}%
  }
\end{table}

Table~\ref{tab:analysis-long-context} reflects this distinction. FKL and
OPD-FKL recover 9.42 and 9.85 LongBench points over Sparse Ref. Recovery
training yields limited improvements on RULER. We measure the fraction
of blocks containing answer-relevant information selected by any KV head. Under
top-\(k\) selection, this selected fraction falls from 87.0\% at 8K to 39.7\%
at 32K; OPD-FKL changes it by only 2.8 points. Sparse prefill restricts how information from unselected blocks
is integrated into contextual representations.

\begin{figure}[H]
  \centering
  \includegraphics[width=\columnwidth]{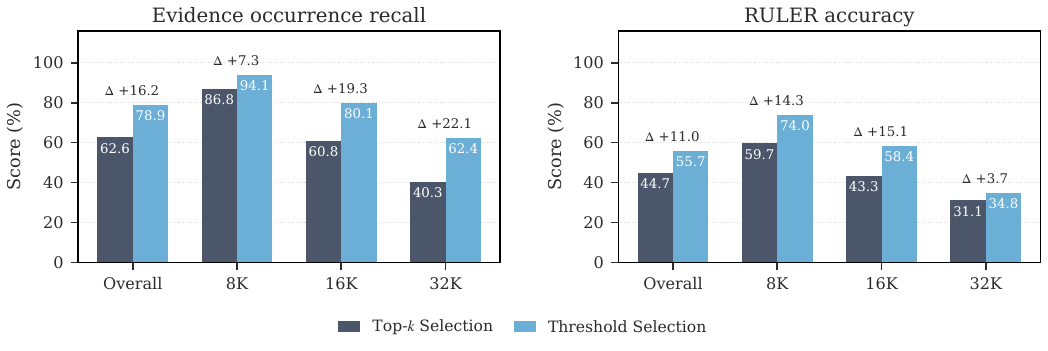}
  \caption{At similar block budgets, changing only prefill block selection
  includes more answer-relevant blocks and improves RULER accuracy across
  context lengths.}
  \label{fig:block-selection-attribution}
\end{figure}

Keeping the checkpoint and sparse decode fixed, we replace only prefill
selection with XAttention-style threshold selection
\citep{xu2025xattention}. At similar block budgets, the selected fraction
rises from 62.6\% to 78.9\%, and RULER accuracy rises from 44.7\% to 55.7\%
(Figure~\ref{fig:block-selection-attribution}). LongBench shows that recovery extends to long-input generation,
while RULER highlights the importance of prefill selection.
SparseOPD and improved selection are complementary: the former
trains behavior on sparse-generated states, while the latter
improves the incorporation of task-relevant prompt information
during prefill.

\subsubsection{Block-Selection Details}

The controlled comparison uses the same Sparse Ref. checkpoint, RULER
validation set, and top-$k$ sparse decode. Thresholds are calibrated by
retained block count on one example from each task--length group; the remaining
168 examples are used for evaluation. Top-$k$ and threshold selection retain
32.0 and 33.0 blocks per KV head on average, respectively.

The eight KV heads under top-$k$ selection often choose the same blocks,
covering 40.7 distinct global blocks per layer despite 120 available slots.
Table~\ref{tab:block-selection-attribution} reports the complete breakdown by
length and task group at the matched block budget.

\begin{table}[!t]
\centering
\caption{Prefill block selection on frozen RULER validation. Relevant blocks
contain information needed for the answer and count as selected if any KV head
selects them. Both conditions use the same checkpoint and sparse decode, while
retaining 32.0 and 33.0 blocks per KV head on average.}
\label{tab:block-selection-attribution}
\footnotesize
\setlength{\tabcolsep}{3.5pt}
\begin{tabular}{@{}lrrr|rrr@{}}
\toprule
& \multicolumn{3}{c|}{Relevant blocks selected (\%)}
& \multicolumn{3}{c}{RULER accuracy (\%)} \\
Slice & Top-$k$ & Threshold & $\Delta$ & Top-$k$ & Threshold & $\Delta$ \\
\midrule
Overall & 62.64 & 78.87 & +16.23 & 44.68 & 55.72 & +11.04 \\
8K & 86.83 & 94.12 & +7.29 & 59.67 & 73.96 & +14.30 \\
16K & 60.81 & 80.11 & +19.30 & 43.28 & 58.38 & +15.10 \\
32K & 40.29 & 62.39 & +22.11 & 31.09 & 34.80 & +3.71 \\
\bottomrule
\end{tabular}

\vspace{0.5em}
\textit{RULER accuracy by task group}\\[-0.2em]
\begin{tabular}{@{}lrrr@{}}
\toprule
Task group & Top-$k$ & Threshold & $\Delta$ \\
\midrule
Needle retrieval & 53.07 & 67.40 & +14.32 \\
Question answering & 31.25 & 45.83 & +14.58 \\
Common-word extraction & 39.58 & 33.12 & -6.46 \\
Variable tracking & 21.25 & 29.79 & +8.54 \\
\bottomrule
\end{tabular}
\end{table}

\FloatBarrier
\subsection{Parameter Update Analysis}
\label{app:parameter-update-geometry}

\subsubsection{Measurements}

We compare the Qwen3-4B CE, FKL, and OPD-FKL checkpoints at steps
$20,40,\ldots,200$ from the same Sparse Ref. checkpoint. The tied input and
output embedding is counted once. Let $\bm{\theta}_0$ denote the common start
and $\Delta\bm{\theta}_t=\bm{\theta}_t-\bm{\theta}_0$ the cumulative update.
The cumulative relative magnitude is
$\lVert\Delta\bm{\theta}_t\rVert_F/\lVert\bm{\theta}_0\rVert_F$. We measure
convergence to the final update direction using
\begin{equation}
  A_t
  =
  \cos(\Delta\bm{\theta}_t,\Delta\bm{\theta}_{200}).
  \label{eq:parameter-update-final-alignment}
\end{equation}
For a parameter group $G$, its update-energy share is
\begin{equation}
  E_G(t)
  =
  \frac{\sum_{W\in G}\lVert\Delta W_t\rVert_F^2}
       {\sum_W\lVert\Delta W_t\rVert_F^2}.
  \label{eq:parameter-update-energy-share}
\end{equation}
The layer analysis renormalizes this quantity over the 36 transformer blocks,
excluding the tied embedding and normalization parameters.

\begin{table}[!t]
  \centering
  \caption{Final Qwen3-4B parameter-update statistics. Relative norms are
  measured against Sparse Ref.; matrix statistics are medians over 252
  attention and MLP projection matrices. Early--final cosine compares the
  step-20 cumulative update with the final update.}
  \label{tab:parameter-update-geometry}
  \scriptsize
  \setlength{\tabcolsep}{3.2pt}
  \begin{tabular}{@{}lrrrr@{}}
    \toprule
    Method
      & \shortstack{Rel. norm\\($\%$)}
      & \shortstack{Early--final\\cosine}
      & \shortstack{Update\\$r_{90}$}
      & \shortstack{Outside original\\rank-64 ($\%$)} \\
    \midrule
    CE      & 0.333 & 0.640 & 772 & 91.62 \\
    FKL     & 0.322 & 0.695 & 739 & 90.67 \\
    OPD-FKL & 0.305 & 0.730 & 704 & 91.16 \\
    \bottomrule
  \end{tabular}
\end{table}

\begin{figure}[H]
  \centering
  \includegraphics[width=0.82\textwidth]{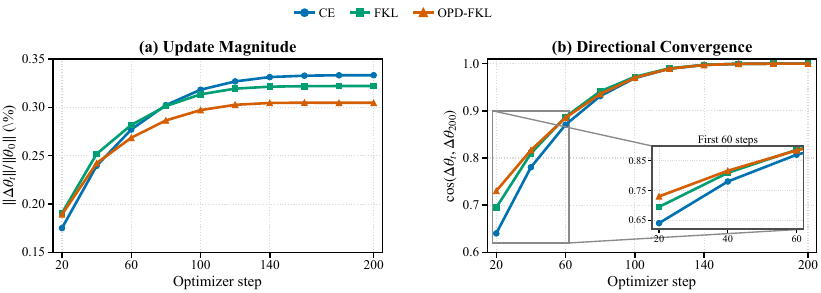}
  \caption{Complete-model update dynamics on Qwen3-4B.
  (a) Cumulative update magnitude relative to the initial weights.
  (b) Alignment with each method's final update direction; the inset enlarges
  the first 60 steps.}
  \label{fig:appendix-parameter-update-dynamics}
\end{figure}

All three methods make similarly small complete-model updates, remaining below
$0.35\%$ of the initial parameter norm. OPD-FKL has the smallest final update
and aligns with its final direction earlier than CE and fixed-state FKL
(Figure~\ref{fig:appendix-parameter-update-dynamics}).

\subsubsection{Cross-Method Update Direction}
\label{app:parameter-update-direction}

We compute the cosine between each pair of complete-model cumulative updates
at every shared checkpoint. The low alignment persists across training,
showing that changing the supervision or the training states redirects the
full-model update rather than merely rescaling it.

\begin{figure}[H]
  \centering
  \includegraphics[width=0.62\textwidth]{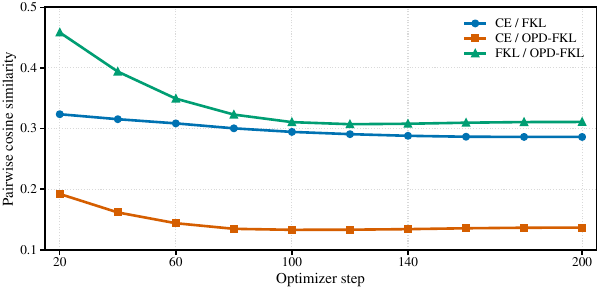}
  \caption{Pairwise cosine similarity between cumulative parameter updates.
  CE, FKL, and OPD-FKL follow distinct update directions throughout recovery
  training.}
  \label{fig:parameter-update-direction}
\end{figure}

\subsubsection{On-Policy States Broadly Redistribute Attention Updates}
\label{app:parameter-update-attention}

\noindent
\begin{minipage}[t]{0.43\textwidth}
\vspace{0pt}
\raggedright
Sparse-state supervision redistributes attention updates across the full GQA
structure. We compare FKL and OPD-FKL after normalizing their complete updates
to equal norm. Each GQA group contains the four query and output heads that
share one key--value head. Figure~\ref{fig:parameter-update-attention} shows
the squared attention-update difference across the 36 layers and eight GQA
groups. Each group carries close to one eighth of the difference, while the
first twelve layers carry $41.9\%$ of it. The resulting change is broad across
attention groups and strongest in earlier layers.
\end{minipage}\hfill
\begin{minipage}[t]{0.53\textwidth}
  \vspace{0pt}
  \centering
  \captionsetup{justification=raggedright,singlelinecheck=false}
  \includegraphics[width=\linewidth]{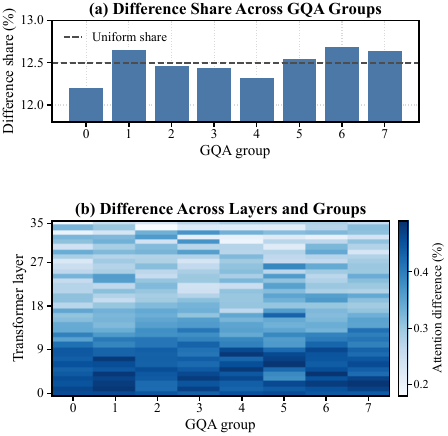}
  \captionof{figure}{Attention-update redistribution induced by sparse states. We
  normalize the complete FKL and OPD-FKL updates to equal norm before taking
  their squared difference. (a) The aggregate difference is distributed
  across all eight GQA groups. (b) The layer--group heatmap shows that the
  difference is strongest in earlier layers.}
  \label{fig:parameter-update-attention}
\end{minipage}

\subsubsection{Update Concentration and Original Structure}
\label{app:parameter-update-subspace}

Following the matrix diagnostics of \citet{zhu2025path} and
\citet{cai2026foresee}, we also analyze all 252 attention and MLP projection
matrices. For each matrix, $r_{90}$ is the smallest number of singular
directions containing $90\%$ of the update energy. To measure change outside
the dominant structure of the original weight, let
$W_0=U\Sigma V^\top$ and let $U_{64},V_{64}$ contain its leading 64 singular
vectors. We report
\begin{equation}
  E_{\perp 64}
  =
  \frac{\lVert(I-U_{64}U_{64}^\top)\Delta W
  (I-V_{64}V_{64}^\top)\rVert_F^2}
  {\lVert\Delta W\rVert_F^2}.
  \label{eq:off-principal-update-energy}
\end{equation}

\begin{figure}[H]
  \centering
  \includegraphics[width=0.82\textwidth]{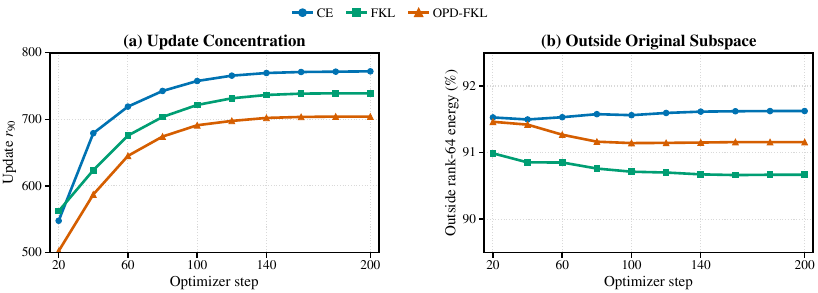}
  \caption{Update concentration and use of the original weight subspaces.
  (a) The number of singular directions required to explain $90\%$ of update
  energy. (b) Update energy outside both original rank-64 subspaces. OPD-FKL
  is slightly more concentrated, while all three methods update primarily
  outside the original dominant structure.}
  \label{fig:parameter-update-subspace}
\end{figure}

The three methods produce broad updates while preserving the original
dominant structure: median $r_{90}$ remains above 700, more than $90\%$ of
update energy lies outside both original rank-64 subspaces, and the original
rank-64 subspaces rotate by less than $0.061^\circ$. This is a shared signature
of sparse recovery across the three objectives. Within that regime, OPD-FKL
has the lowest $r_{90}$ and is therefore slightly more concentrated than CE
and FKL.

\section{Experimental Details}
\label{app:experimental-details}

\subsection{Models and Sparse Attention}

Dense Ref. and Sparse Ref. share identical weights. Dense Ref. uses
FlashAttention-2 causal attention; Sparse Ref. uses the block-sparse execution
used throughout training and evaluation. The KV cache is partitioned into
128-token blocks. For each query block and KV head, the main Top-$k$ pattern
includes one sink block, the 16 most recent blocks, and 15 additional global
blocks.

Global blocks use normalized query--key similarity. We average the query heads
associated with each KV head, use the first token as the query-block summary,
and mean-pool each key block. Their dot product selects the 15 highest-scoring
causal blocks. Prefill and decode use the same rule and budget across methods
and model scales.

Block-Top-$p$ converts the same normalized query--key scores into a dynamic
block budget. For causal-visible blocks $\mathcal{C}$, it computes
\begin{equation}
  z_b
  =
  \frac{\langle \operatorname{norm}(\bar{q}),
  \operatorname{norm}(\bar{k}_b)\rangle}{\tau},
  \qquad
  \pi_b
  =
  \frac{\exp(z_b)}{\sum_{j\in\mathcal{C}}\exp(z_j)}.
  \label{eq:block-top-p-router}
\end{equation}
The selector sorts blocks by $\pi_b$ and retains the shortest prefix whose
cumulative mass reaches $p$. Our post-training experiments use $p=0.8$,
$\tau=0.1$, 128-token blocks, and a shared candidate set containing every
causal-visible block. The cumulative selector directly determines the retained
set.

During prefill, the query anchor supplies the current block's key summary,
maintaining causal routing within the block. Contiguous attention consumes the
resulting block mask directly. Paged decode represents each request and KV head
with a ragged block list and refreshes the selection at every generated token.
The same routing rule is used during training and evaluation.

Top-$k$ and top-$p$ capture two common KV selection principles in contemporary
sparse attention: retaining a fixed number of high-scoring candidates or
adapting that number to their score mass. Existing systems instantiate these
principles with different scorers, granularities, and kernels. We implement both
within one block-sparse backend so that the checkpoint, scoring function,
mandatory context, and prefill and decode kernels remain controlled across
training objectives. This common implementation isolates recovery training
from system-specific differences while covering both top-$k$ and top-$p$
sparse attention.

Qwen models use their released tokenizer and chat template. Ministral-3-14B
uses its canonical Tekken tokenizer and native chat-completion encoding. All
models are trained and evaluated in BF16.

\subsection{Training Data}

The fixed training set contains 3,200 complete trajectories: 1,404 reasoning
trajectories, 420 long-context replay trajectories, and 1,376 code
trajectories. Because trajectory lengths differ, batches are scheduled by
scored tokens to obtain the 40\% reasoning, 25\% replay, and 35\% code mixture
reported in Section~\ref{sec:experiments}.

Reasoning trajectories are generated by the corresponding Dense Ref. on
OpenMathReasoning, AIME 2024--2025, and HMMT 2024--2025 problems. Long-context
replay combines RULER-style synthetic prompts disjoint from evaluation with
the training splits of HotpotQA, 2WikiMultiHopQA, and Qasper at sequence
lengths from 8K to 40K
\citep{yang2018hotpotqa,ho2020constructing,dasigi2021qasper}. Code trajectories
are complete, correct, naturally
terminated Dense Ref. solutions to 800 LiveCodeBench v1--v5 problems. We
reserve the latest 80 problems from the v5 increment for development and use
the 175-problem v6 increment only for final testing.

CE and FKL train on the Dense Ref. trajectories. SparseOPD uses the
same prompts and source proportions, but generates new completions with the
current sparse student. Each method owns its collected trajectories; responses
are not shared across methods.

\subsection{Optimization and On-Policy Collection}

All methods update every model parameter for 200 optimizer steps. The 3,200
sequence visits form one length-bucketed pass with a global batch size of 16.
We use AdamW, BF16 training, and gradient checkpointing.
Table~\ref{tab:training-hyperparameters} lists the shared configuration.

\begin{table}[!t]
  \centering
  \caption{Default training configuration.}
  \label{tab:training-hyperparameters}
  \footnotesize
  \setlength{\tabcolsep}{8pt}
  \renewcommand{\arraystretch}{1.00}
  \begin{tabular}{@{}p{0.38\textwidth}p{0.20\textwidth}@{}}
    \toprule
    Item & Value \\
    \midrule
    Training steps & 200 \\
    Global batch size & 16 sequences \\
    Sequence lengths & 8K, 16K, 32K, 40K \\
    Optimizer & AdamW \\
    Learning rate & $1\times10^{-5}$ \\
    Weight decay & 0.1 \\
    Adam $\beta_1,\beta_2$ & 0.9, 0.95 \\
    Schedule / warmup & Cosine / 0.03 \\
    Gradient clipping & 1.0 \\
    Precision & BF16 \\
    KL support / temperature & Top-64 union and tail / 1.0 \\
    SparseOPD refresh interval & 20 steps \\
    Rollout sampling & $T=0.6$, top-$p=0.95$, top-$k=20$ \\
    \bottomrule
  \end{tabular}
\end{table}

SparseOPD uses ten rounds of 20 optimizer steps. Each round begins with fresh
trajectories from the current sparse student on the next 320 prompts. The
frozen dense teacher scores every visited prefix, and the student performs 20
updates on those sparse states. All methods share the prompt schedule, token
mixture, optimizer budget, and sparse attention configuration.

For FKL and RKL, teacher and student probabilities are evaluated on the union
of their top-64 tokens, with all remaining probability aggregated into one
tail event. OPD-CE instead uses the dense teacher's most likely token at each
sparse state. This isolates state collection from distribution supervision.

\subsection{Low-Probability Selective Supervision}
\label{app:lowp40-implementation}

LowP-40 follows the complete \OPDFKL{} training contract and changes the
supervised-position fraction from 100\% to 40\%. For a trajectory with eligible
generated actions $y_1,\ldots,y_n$, let
\begin{equation}
  \ell_t = \log p_{\theta_r}(y_t\mid s_t)
\end{equation}
be the unwarped sampled-token log-probability recorded by the round-$r$ sparse
student during rollout. The selector retains
\begin{equation}
  k = \max\!\left(1,\left\lceil 0.4n\right\rceil\right)
\end{equation}
positions with the smallest $\ell_t$ within each trajectory. Action index
resolves ties, and the retained positions return to sequence order before
training. The eligible set incorporates the existing periodic-repetition mask.

The dense teacher and sparse student process each complete trajectory prefix.
Their selected hidden states are gathered before the vocabulary projections,
and the Top-64 union-tail FKL is evaluated on these compact tensors. Each round
manifest records the eligible and retained token counts, selection rule,
log-probability source, and realized supervision ratio.

\subsection{Token-Level Concentration of Distribution Supervision}
\label{app:token-signal-concentration}

\subsubsection{Measurement Protocol}

We track all ten Qwen3-4B \OPDFKL{} checkpoints at steps
$20,40,\ldots,200$. Each checkpoint generates fresh sparse trajectories from
a fixed panel of 24 prompts, evenly divided among reasoning, code, and
long-context tasks. Each trajectory contributes at most 96 evenly spaced
generated positions. Steps 20, 100, and 200 include a second rollout seed. The
resulting analysis contains 29,607 positions from 312 trajectories.

At each position, we compute full-vocabulary and Top-64 union-tail FKL and RKL.
For objective $D$, its logit gradient and gradient energy are
\begin{equation}
  \mathbf g_t^{D}=\nabla_{\mathbf z_t}\mathcal L_D,
  \qquad
  e_t^{D}=\lVert\mathbf g_t^{D}\rVert_2^2,
\end{equation}
where $\mathbf z_t$ denotes the sparse student's logits. Distribution signal
is the share of KL carried by a group of positions; gradient signal is its
share of $e_t^D$. Sampled-token increase records whether the gradient step
raises the logit of the generated token and measures direction independently
of magnitude. All gradient measurements in this section are therefore in
logit space. We first aggregate within each trajectory and then average across
trajectories, giving every trajectory equal weight.

\subsubsection{Marginal Signal Concentration}

\begin{figure}[H]
  \centering
  \includegraphics[width=0.88\textwidth]{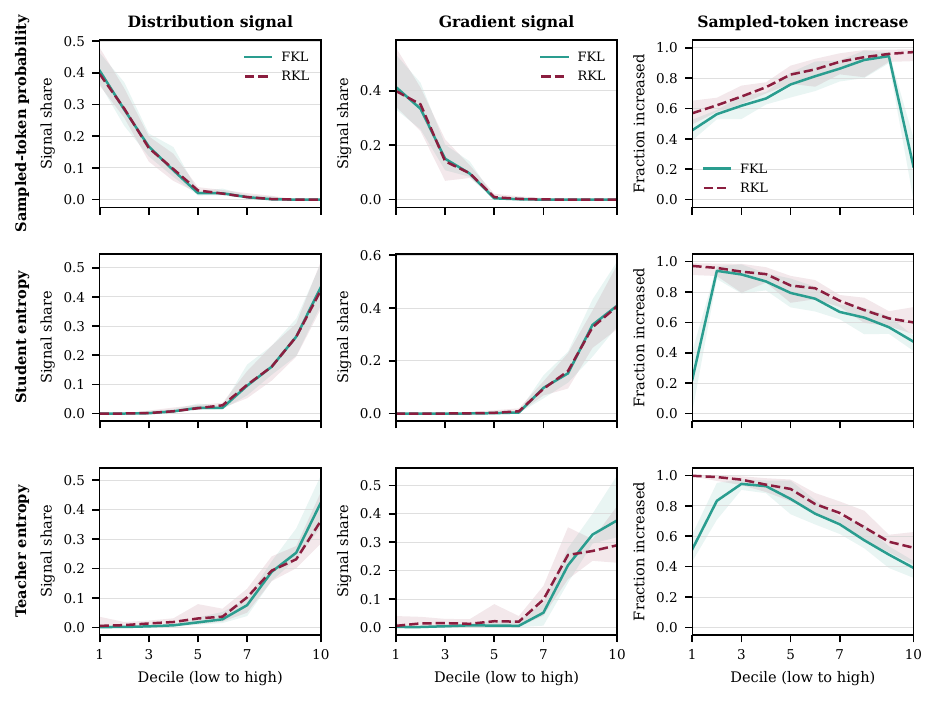}
  \caption{Marginal distribution and gradient signals. Positions are divided
  into deciles by sampled-token probability, student entropy, or teacher
  entropy. Solid lines show FKL and dashed lines show RKL; curves average ten
  checkpoints and bands span their minimum and maximum. The final column gives
  the fraction of positions whose sampled-token logit is increased.}
  \label{fig:appendix-teacher-signal-marginals}
\end{figure}

Low-probability and high student-entropy positions carry most of both KL
objectives and their gradient energy
(Figure~\ref{fig:appendix-teacher-signal-marginals}). The lowest-probability
20\% carry 69.0\% of FKL, 68.3\% of RKL, 74.7\% of FKL gradient energy, and
74.9\% of RKL gradient energy. The highest student-entropy 20\% give closely
matched shares of 69.7\%, 68.6\%, 74.5\%, and 73.4\%, respectively. Teacher
entropy is more objective-sensitive: its highest 20\% capture 70.4\% of FKL
gradient energy and 55.9\% of RKL gradient energy. The direction curves are
interpreted together with the energy curves; high-probability and low-entropy
positions carry negligible gradient magnitude.

\FloatBarrier
\subsubsection{Joint Structure and Selection Frontier}

\begin{figure}[H]
  \centering
  \includegraphics[width=0.88\textwidth]{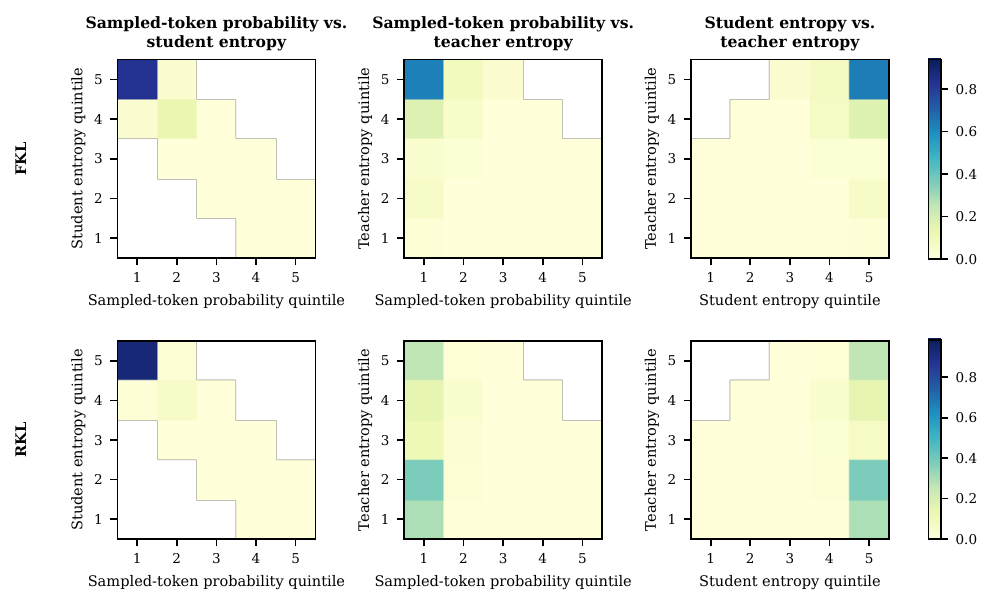}
  \caption{Joint gradient-energy allocation. Each axis divides positions into
  quintiles from low to high. The upper row shows FKL and the lower row shows
  RKL. Probability and student entropy isolate one shared high-signal region,
  whereas teacher entropy produces a stronger objective-dependent pattern.}
  \label{fig:appendix-teacher-signal-joint}
\end{figure}

The lowest-probability, highest student-entropy cell contains approximately
19\% of positions and dominates both objectives
(Figure~\ref{fig:appendix-teacher-signal-joint}). Probability and student
entropy therefore identify nearly the same high-signal region. Their individual
rankings reach the same selection frontier as the combined ranking.

\begin{figure}[H]
  \centering
  \includegraphics[width=\textwidth]{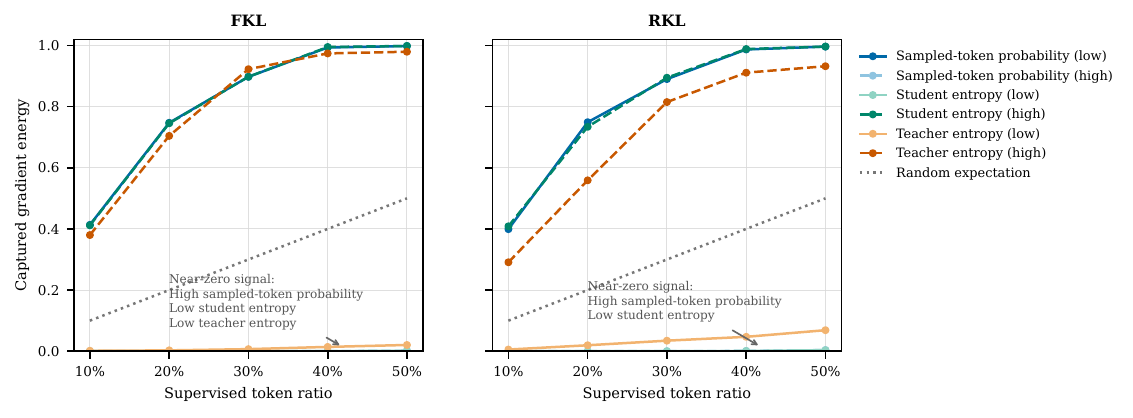}
  \caption{Gradient energy captured as the supervised token ratio increases.
  The gray diagonal is random selection. Low sampled-token probability and
  high student entropy rise fastest for both FKL and RKL; the arrows collect
  the opposite tails whose captured energy remains near zero.}
  \label{fig:appendix-teacher-signal-frontier}
\end{figure}

At a 30\% budget, low sampled-token probability captures 89.7\% of FKL and
89.0\% of RKL gradient energy; high student entropy captures 89.8\% and 89.5\%.
At 40\%, the corresponding shares reach 99.3\% and 98.7\% for probability and
99.5\% and 98.8\% for student entropy. Every checkpoint exceeds 90\% capture at
this budget, and the Top-64 training objective reproduces the same frontier.
Sampled-token log-probability matches the entropy selector while using values
already recorded during rollout.

\FloatBarrier
\subsubsection{Persistence Across Training}

\begin{figure}[H]
  \centering
  \includegraphics[width=0.88\textwidth]{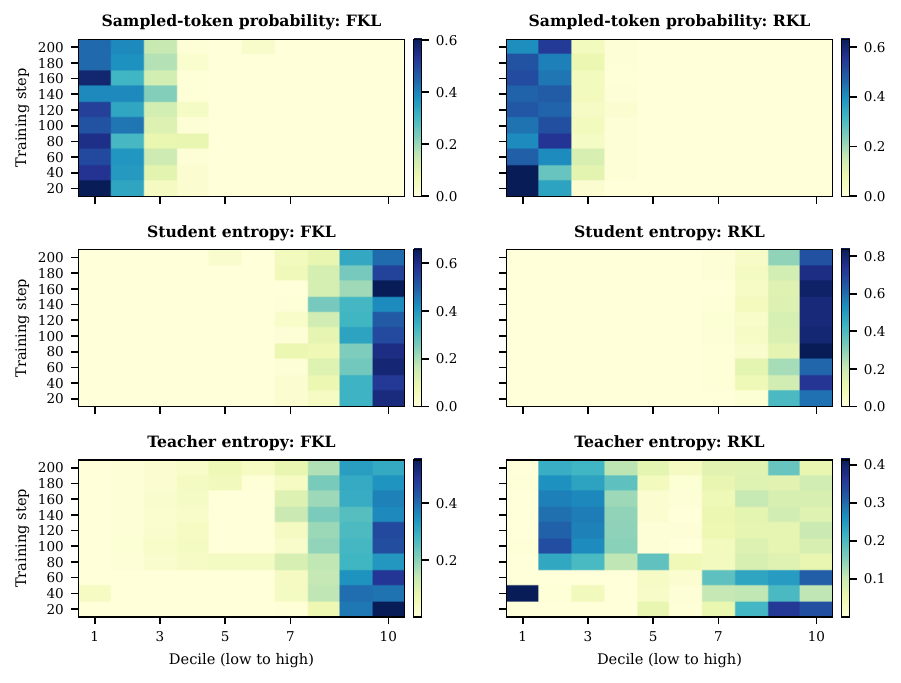}
  \caption{Gradient-energy allocation from step 20 to 200. Columns show FKL
  and RKL; rows group positions by sampled-token probability, student entropy,
  and teacher entropy. Darker cells carry a larger share of the checkpoint's
  gradient energy.}
  \label{fig:appendix-teacher-signal-dynamics}
\end{figure}

Low probability and high student entropy remain concentrated throughout all
ten checkpoints (Figure~\ref{fig:appendix-teacher-signal-dynamics}). Their
profiles also reproduce under the second rollout seeds at steps 20, 100, and
200, with correlations from 0.895 to 0.993. Teacher entropy varies more across
training, especially for RKL, matching its objective-dependent marginal and
joint profiles.

\FloatBarrier
\subsubsection{Relation to Sequence Position}

\begin{figure}[H]
  \centering
  \begin{subfigure}{\textwidth}
    \centering
    \includegraphics[width=\textwidth]{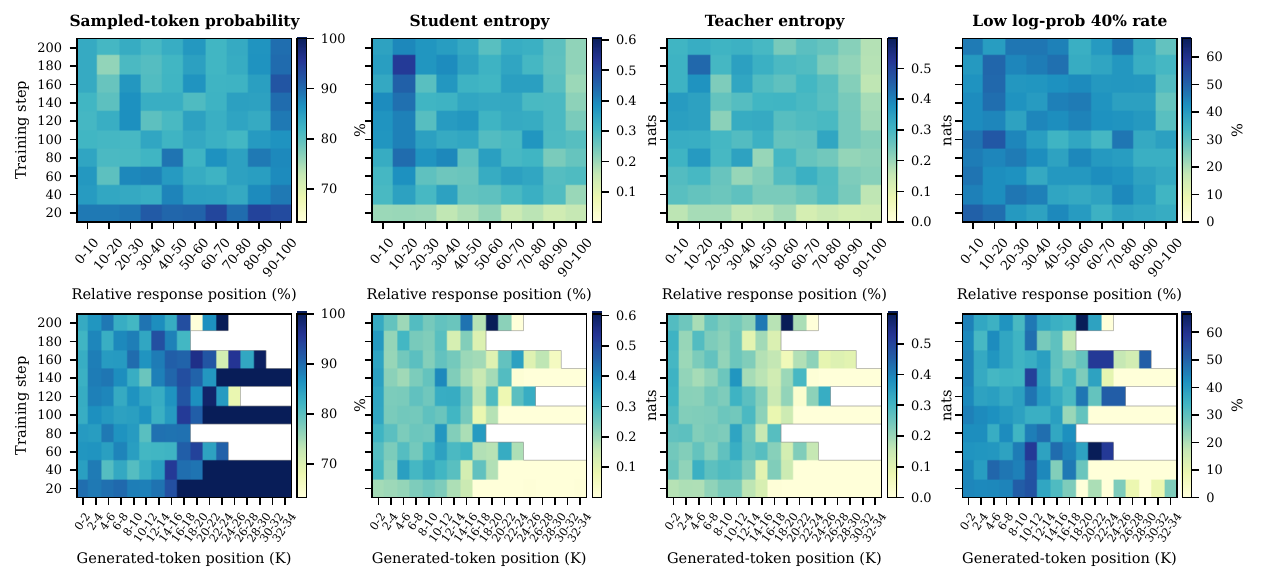}
    \caption{Probability and entropy by relative and absolute response position.}
  \end{subfigure}

  \vspace{0.6em}
  \begin{subfigure}{0.82\textwidth}
    \centering
    \includegraphics[width=\textwidth]{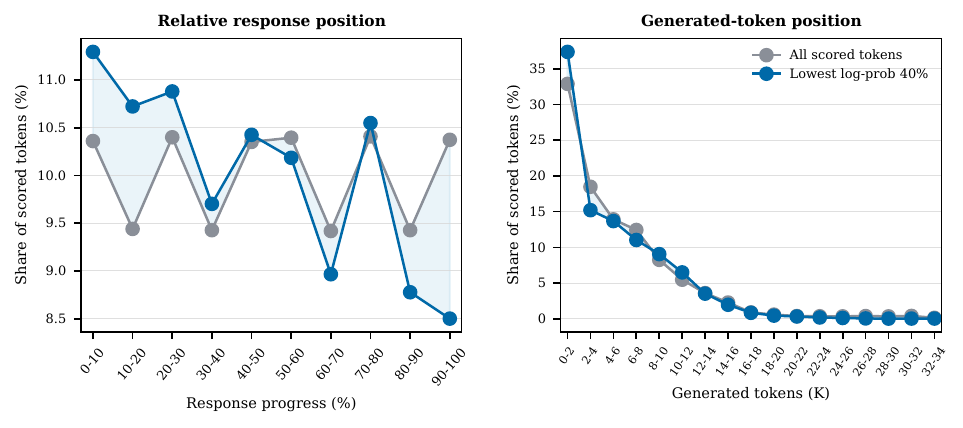}
    \caption{Distribution of positions selected by the lowest-probability 40\%.}
  \end{subfigure}
  \caption{Relation between token-level uncertainty and generated response
  position. Relative bins span 10\% of each response and absolute bins span
  2,000 generated tokens.}
  \label{fig:appendix-teacher-signal-position}
\end{figure}

Relative response progress produces a modest, task-dependent shift: the
fraction selected by LowP-40 changes from 44.7\% in the first 20\% of a response
to 35.1\% in the final 20\%, with a flatter profile on reasoning trajectories.
Absolute positions through 16K fluctuate without a monotonic pattern. Of all
LowP-40 positions, 77.3\% occur before 8K, closely matching the 77.7\% share of
all measured positions. The values beyond 16K reflect the small subset of
trajectories that reach those lengths. Sequence position therefore provides a
weak basis for allocating supervision. LowP-40 ranks eligible tokens
within every complete trajectory, preserving coverage across the full rollout
while concentrating FKL computation on high-signal positions.

\FloatBarrier
\clearpage
\subsection{GRPO and OPRD Baselines}

\GRPO{} and \OPRD{} use the Qwen3-4B Sparse Ref. common-start checkpoint, the
same sparse attention configuration, and the same 200-step training budget as
the main recovery methods. Each optimizer step consumes 16 sparse-policy
trajectories from the shared code-aware prompt pool. \GRPO{} constructs each
step from four scheduled prompts and four fixed-seed completions per prompt;
\OPRD{} uses the shared 16-visit step schedule.

\paragraph{GRPO.}
Every optimizer step begins with a fresh rollout from the current sparse
policy. For response $i$ in prompt group $g$, the verifier reward $r_i$ defines
the group-relative advantage
\begin{equation}
  A_i
  =
  \frac{r_i-\operatorname{mean}_{j\in g}(r_j)}
       {\operatorname{std}_{j\in g}(r_j)+10^{-6}}.
  \label{eq:grpo-group-advantage}
\end{equation}
The likelihood ratio uses the behavior probability recorded during rollout,
$\rho_{i,t}=\exp(\log q_\theta(a_{i,t}\mid s_{i,t})-
\log q_{\mathrm{beh}}(a_{i,t}\mid s_{i,t}))$. We optimize
\begin{equation}
  \mathcal{L}_{\mathrm{GRPO}}
  =
  -\operatorname{mean}_{i}\operatorname{mean}_{t\in M_i}
  \min\!\left(
    \rho_{i,t}A_i,
    \operatorname{clip}(\rho_{i,t},0.8,1.2)A_i
  \right),
  \label{eq:grpo-baseline-loss}
\end{equation}
where $M_i$ contains the valid response tokens. Math uses exact-answer rewards,
code uses test-case rewards, and long-context tasks use their normalized task
scores. Sampling uses temperature $1.0$, top-$p=1.0$, and top-$k=0$. The loss
first averages over response tokens and then over trajectories. We use a
learning rate of $10^{-5}$.

\paragraph{OPRD.}
\OPRD{} uses 10 rounds of 20 updates, with 320 fresh sparse-policy trajectories
collected at the start of each round. The frozen dense teacher and sparse
student read the same token sequence. For every transformer layer, we minimize
raw hidden-state MSE over the final 2,000 valid response positions:
\begin{equation}
  \mathcal{L}_{\mathrm{OPRD}}
  =
  \frac{1}{|\mathcal{L}|}
  \sum_{l\in\mathcal{L}}
  \frac{1}{\sum_t m_t}
  \sum_t m_t\frac{1}{d}
  \left\|
    h_{\theta,t}^{(l)}-\operatorname{sg}\!\left(h_{T,t}^{(l)}\right)
  \right\|_2^2,
  \label{eq:oprd-baseline-loss}
\end{equation}
where $m_t$ selects supervised response positions and $d$ is the hidden width.
The loss coefficient is $1.0$, teacher activations are stop-gradient, and the
learning rate is $10^{-5}$.

\subsection{Evaluation Protocols}

\paragraph{Mathematical reasoning.}
AIME 2026 contains 30 problems and HMMT February 2026 contains 33 problems. We sample eight thinking-enabled generations per problem using
temperature 0.6, top-$p=0.95$, and top-$k=20$. The maximum generation
length is 32K tokens for Qwen3-4B and Qwen3-14B, and 48K tokens
for Ministral-3-14B. Mean@8 is sample accuracy,
Pass@8 is the fraction of problems solved by at least one sample, and hit-cap
is the fraction of generations that reach the output limit. Answers are scored
with the fixed MathArena evaluation protocol.

\paragraph{Code.}
LiveCodeBench v6 contains 175 held-out problems. We generate one thinking-enabled greedy completion per problem,
with a maximum generation length of 32K tokens for Qwen3-4B and
Qwen3-14B, and 48K tokens for Ministral-3-14B. Hit-cap is the fraction of generations that reach the corresponding
model's generation limit.

\paragraph{Long-context tasks.}
RULER evaluation contains 13 synthetic tasks at 8K, 16K, and 32K context
lengths; we report the macro average across the 39 task--length combinations.
LongBench contains 21 datasets and is reported as the macro average of their
official metrics. Both suites use greedy non-thinking generation.

\subsection{Efficiency Measurement}
\label{app:efficiency-measurement}

The left panel of Figure~\ref{fig:efficiency-tradeoff} measures Qwen3-4B decode
throughput on one RTX 6000D GPU. It compares page-native sparse execution with
FlashAttention-2 dense execution in BF16 at 8K, 16K, and 32K context lengths
and batch sizes 1, 4, and 8. Each setting uses 8 warmup tokens, 128 measured
tokens, and five repeats; speedup is the ratio of median latencies.

The right panel measures complete HMMT requests on the same GPU and runtime.
For each endpoint, we generate eight samples for each of the 33 problems and
measure elapsed time from prefill through the end of decode. Model loading is
excluded. Request-level speedup is the ratio of aggregate Dense Ref. time to
aggregate endpoint time over the matched requests. Pass@8 and hit-cap are
computed from the same generations; circle area visualizes the hit-cap rate.

\subsection{Training-Time Overhead of Fixed-State and On-Policy Distillation}
\label{app:training-time-overhead}

We report wall-clock time on the eight-GPU RTX 6000D setup specified in
Section~\ref{sec:experiments}. Rollout collection uses four concurrent
collector processes per GPU. Total recovery time includes trajectory rollout,
teacher scoring, parameter updates, data preparation, checkpointing,
and round orchestration.

\begin{table}[H]
  \centering
  \caption{Total training wall-clock time on eight NVIDIA RTX 6000D GPUs.}
  \label{tab:training-time-overhead}
  \scriptsize
  \setlength{\tabcolsep}{4.2pt}
  \renewcommand{\arraystretch}{1.04}
  \begin{tabular}{lp{0.28\textwidth}r}
    \toprule
    Method & Rollout schedule
      & \shortstack{Total wall-clock\\time (h)} \\
    \midrule
    \FKL{} & Dense teacher, generated once
      & 26.40 \\
    \rowcolor{OPDRow}
    \OPDFKL{} & Sparse student, refreshed every 20 steps
      & 22.70 \\
    \rowcolor{OPDRow}
    \OPDFKL{} LowP-40\% & Sparse student, refreshed every 20 steps
      & 19.04 \\
    \bottomrule
  \end{tabular}
\end{table}

\OPDFKL{} uses sparse rollout and refreshes its trajectories throughout
training, reaching 22.70 hours for one complete run. LowP-40 preserves this
refresh schedule and reduces total recovery time to 19.04 hours.

The fixed-state trajectories can be reused across training seeds. After their
one-time 18.33-hour construction, each additional \FKL{} run costs 8.07 hours.
For $N$ training runs, its average cost is therefore
\begin{equation}
  \overline{C}_{\mathrm{FKL}}(N)
  = 8.07 + \frac{18.33}{N}\ \text{hours per run}.
\end{equation}
Each \OPDFKL{} run follows its own sequence of student checkpoints and visited
states, so policy-dependent collection remains part of every run.

\begin{table}[H]
  \centering
  \caption{Average wall-clock per training run when fixed-state \FKL{}
  trajectories are reused across training seeds. On-policy trajectories follow
  each run's evolving student and are recollected independently.}
  \label{tab:training-time-amortization}
  \small
  \setlength{\tabcolsep}{7pt}
  \renewcommand{\arraystretch}{1.04}
  \begin{tabular}{rrrr}
    \toprule
    Training runs
      & \shortstack{Static \FKL{}\\(h/run)}
      & \shortstack{\OPDFKL{}\\(h/run)}
      & \shortstack{LowP-40\\(h/run)} \\
    \midrule
    1 & 26.40 & 22.70 & 19.04 \\
    2 & 17.24 & 22.70 & 19.04 \\
    3 & 14.18 & 22.70 & 19.04 \\
    Many & 8.07 & 22.70 & 19.04 \\
    \bottomrule
  \end{tabular}
\end{table}

\end{document}